\documentclass{article} 
\usepackage{iclr2027_conference,times}

\iclrfinalcopy

\IfFileExists{math_commands.tex}{

\usepackage{amsmath,amsfonts,bm}

\def\eqref#1{equation~\ref{#1}}

\def\1{\bm{1}}

\DeclareMathAlphabet{\mathsfit}{\encodingdefault}{\sfdefault}{m}{sl}
\SetMathAlphabet{\mathsfit}{bold}{\encodingdefault}{\sfdefault}{bx}{n}

}{}

\usepackage[utf8]{inputenc}
\usepackage[T1]{fontenc}
\usepackage{amsmath,amssymb,amsfonts,mathtools,bm}
\usepackage{graphicx}
\usepackage{booktabs}
\usepackage{multirow}
\usepackage{array}
\usepackage{xcolor}
\usepackage{xspace}
\usepackage{enumitem}
\usepackage{microtype}
\usepackage{url}
\usepackage{hyperref}
\usepackage[nameinlink,capitalize]{cleveref}
\usepackage{algorithm}
\usepackage{algpseudocode}
\usepackage{tabularx}
\usepackage{makecell}
\usepackage{rotating}
\usepackage{booktabs}
\usepackage{caption}
\usepackage{tcolorbox}
\usepackage{wrapfig}
\usepackage{multirow}
\usepackage{relsize}
\usepackage{bm}
\usepackage{placeins}
\usepackage[table]{xcolor}
\tcbuselibrary{breakable}

\newcolumntype{Y}{>{\hsize=0.85\hsize\centering\arraybackslash}X}
\newcolumntype{Z}{>{\hsize=1.45\hsize\centering\arraybackslash}X}
\newcolumntype{C}[1]{>{\centering\arraybackslash}p{#1}}
\newcommand{\equikey}{\textsc{EquiKey}\xspace}
\newcommand{\equikeyvla}{\textsc{EquiKey-VLA}\xspace}
\newcommand{\rev}[1]{#1}

\title{\textls[-15]{EquiKey: Object-Centric SE(3)-Equivariant Keypose Guidance for One-Shot VLA Adaptation}}

\author{%
\begin{minipage}{0.98\textwidth}
\centering
\vspace{12pt}%
\textbf{Zhian Su}$^{*,1}$,
\textbf{Wei Yu}$^{*,1}$,
\textbf{Yicheng Ma}$^{1}$,
\textbf{Xidan Zhang}$^{1}$,
\textbf{Weijie Kong}$^{2}$,
\textbf{Huixu Dong}$^{\dagger,1,3}$
\\[8pt]
{\normalfont\mdseries
$^{1}$Grasp Lab, Zhejiang University,
$^{2}$The University of Hong Kong,
$^{3}$Torch Kernel Co., Ltd.}
\\[2pt]
{\normalfont\mdseries
$^{*}$Equal Contribution,
$^{\dagger}$Corresponding Author}
\\[2pt]
{\normalfont\ttfamily
\{za\_su, huixudong\}@zju.edu.cn}
\end{minipage}%
}

\newcommand{\ours}{\textsc{EquiKey}\xspace}
\newcommand{\pio}{\ensuremath{\pi_{0.5}}\xspace}
\newcommand{\SEthree}{\ensuremath{\mathrm{SE}(3)}\xspace}

\newcommand{\maybeincludegraphics}[2]{%
  \IfFileExists{#1}{\includegraphics[width=#2]{#1}}{%
    \fbox{\parbox[c][0.22\textheight][c]{0.95\linewidth}{\centering
    Figure placeholder: \texttt{\detokenize{#1}}\\[2mm]
    Replace with a publication-quality vector figure.}}}}

\begin{document}
\maketitle

\begin{abstract}
Vision-Language-Action (VLA) models acquire broad semantic and visuomotor priors from large-scale robot data, yet adapting them to novel manipulation tasks remains challenging when only a single demonstration is available. In particular, a generalist VLA may recognize task-relevant objects and reuse familiar motor skills while still failing to infer the precise three-dimensional configurations required for successful execution. \rev{We introduce a hierarchical framework for one-shot
VLA adaptation that integrates \ours, an object-centric
\SEthree-equivariant keypose predictor, with
\equikeyvla, a pretrained keypose-conditioned VLA policy. Given a single demonstration of a novel task, \equikey learns to infer a sparse sequence of
task-relevant keyposes, which provide explicit geometric guidance to the frozen \equikeyvla.} During execution, the predicted keypose sequence is temporally scheduled as high-level geometric targets, while \equikeyvla generates dense continuous actions conditioned on the latest observation. 
On 10 one-shot OOD tasks in RoboTwin 2.0, our method achieves
average success rates of 77.1\% and 76.9\% under the Easy and Hard settings,
improving the strongest VLA baseline by 42.5\% and 44.6\% and the strongest task-specific one-shot adaptation baseline by 26.5\% and
33.6\%, respectively. In real-world one-shot Task-OOD experiments, our method achieves
a 73.3\% success rate, substantially outperforming the strongest baseline at
18.3\%. These results demonstrate that sparse \SEthree-equivariant keypose
guidance provides an effective interface for combining geometric inductive
biases with the semantic and visuomotor capabilities of pretrained VLA models.
\end{abstract}

\section{Introduction}
\label{sec:introduction}

Robotic foundation models have advanced rapidly in recent years, demonstrating promising performance in robotic manipulation~\citep{kim2024openvla,black2025pi_,wang2026qwen,su2026igrft}. Unlike traditional manipulation policies~\citep{chi2025diffusion,zhao2023learning,su2025construction,ma2026sid,dong2026enabling}, Vision-Language-Action (VLA) models act as generalists pretrained on large-scale embodied datasets, thereby acquiring broad semantic and visuomotor priors~\citep{black2025pi_,gr00tn1_2025,zheng2025x,pi07}. However, existing VLA models exhibit limited generalization and lack zero-shot or few-shot transfer capabilities to novel tasks~\citep{kim2025fine,fei2025libero}. A primary bottleneck to VLA generalization is the difficulty of identifying correct execution trajectories from the vast, high-dimensional, and previously unseen action distribution of a novel task~\citep{li2025controlvla}. Consequently, adapting to novel tasks heavily relies on task-specific fine-tuning with substantial demonstration datasets covering the target action distribution. Yet, unlike the internet-scale text or video corpora leveraged by LLMs, real-world robotic data remains remarkably scarce and expensive to acquire~\citep{khazatsky2024droid}. To address this challenge, we explore whether VLA models can achieve enhanced generalization and one-shot task adaptation without relying on scaling up backbone parameters or expanding pre-training datasets.

A promising paradigm for improving sample efficiency and generalization in robotic manipulation is encoding equivariance into the system~\citep{huang2022equivariant,huang2024fourier}. \rev{For a given manipulation task, the manipulated objects inherently possess spatial regularities: when an object's \SEthree pose changes, the corresponding task-relevant
keyposes can transform accordingly, providing transferable
geometric guidance without requiring the policy to
learn every possible spatial configuration from scratch.} \rev{Therefore, incorporating \SEthree-equivariant modules
as geometric guidance for VLA} enables the extraction of object-centric geometric priors from a one-shot demonstration set, maintaining robust generalization under \SEthree spatial pose variations. By leveraging these \SEthree-equivariant geometric priors as guidance, pre-trained VLA models, which inherently possess strong task-level semantic understanding, can execute novel tasks without requiring costly fine-tuning of the large-scale backbones.

\rev{Based on these insights, we propose a framework
for one-shot VLA adaptation that integrates \textbf{\equikey},
an object-centric \SEthree-equivariant keypose predictor,
with \textbf{\equikeyvla}, a pretrained keypose-conditioned VLA policy.
To the best of our knowledge, this is the first framework
to incorporate \SEthree-equivariant keypose guidance
into pretrained VLA models for one-shot task adaptation.
Specifically, \equikey predicts task-specific keypose sequences
as geometric priors, while \equikeyvla generates continuous
actions conditioned on these priors and the current observations.} We evaluate our method on RoboTwin 2.0 simulation benchmark~\citep{chen2025robotwin} across 10
one-shot OOD tasks, where it achieves average success rates of 77.1\% and 76.9\% under Easy
and Hard settings, outperforming the strongest VLA baseline by up to 44.6\% and the strongest one-shot adaptation baseline by up to 33.6\%. Real-world experiments further demonstrate average success rates of 66.7\% on spatial OOD and 73.3\% on one-shot Task-OOD. These results demonstrate that our method not only improves the spatial generalization capability of VLA models but also enables strong one-shot adaptation to novel tasks.

Our main contributions are summarized as follows:
\begin{enumerate}[leftmargin=1.4em,itemsep=1pt,topsep=2pt]
    \item We propose \equikey, a lightweight \SEthree-equivariant keypose sequence predictor with fewer than 3M parameters
    that learns object-centric geometric priors from a single demonstration.
    \item We present \equikeyvla, a novel architecture that conditions action generation on \SEthree-equivariant geometric guidance without requiring extensive fine-tuning.
    \item We conduct evaluations in both simulation and real-world environments, demonstrating significant improvements in spatial generalization and one-shot adaptation over strong baselines.
\end{enumerate}

\begin{figure}[t]
    \centering
    \includegraphics[width=\linewidth]{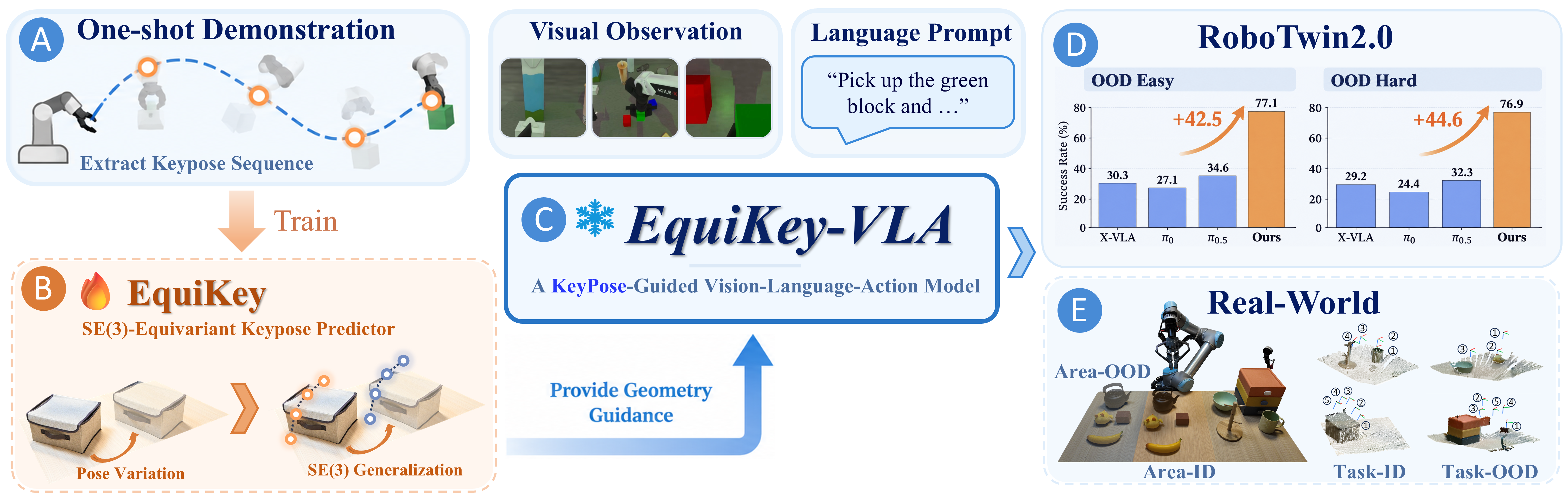}
    \caption{
    \textbf{Overview of EquiKey.}
    Given a single demonstration of a novel task, we automatically construct keypose supervision (A) to train \equikey for predicting an \SEthree-equivariant keypose sequence (B).
    The predicted keyposes provide geometric guidance to the frozen keypose-conditioned \equikeyvla for action generation (C).
    Simulation results demonstrate strong one-shot adaptation capability (D), while real-world experiments further validate the effectiveness of our approach (E).
    }
    \label{fig:overview}
\end{figure}

\section{Related Work}
\label{sec:related_work}

\paragraph{Vision-Language-Action Models and Generalization.}
Vision-Language-Action (VLA) models aim to build generalist robotic policies by leveraging large-scale vision-language representations and embodied demonstration data for end-to-end action generation. Early autoregressive VLA models~\citep{brohan2022rt,zitkovich2023rt,kim2024openvla} discretize robot actions into tokens and generate them with LLM backbones, while recent VLA models synthesize continuous action chunks via flow matching~\citep{black2025pi_,black2410pi0,gr00tn1_2025,zheng2025x,shukor2025smolvla,zhai2025igniting,kong2026affordvla}. Despite their promising performance, existing models still require fine-tuning on tens or hundreds of demonstration trajectories for downstream tasks, lacking generalization to unseen tasks~\citep{kim2025fine}. Several recent studies have explored data-efficient adaptation using one-shot demonstrations~\citep{li2025controlvla,zhao2025mos,chen2025see}, but these approaches primarily rely on skill-space calibration or video demonstration imitation, both of which require fine-tuning the VLA backbone. In contrast, our method does not directly fine-tune the VLA backbone to cover the action distribution of a novel task. Instead, it extracts task-relevant geometry priors from a single demonstration and uses an \SEthree-equivariant predictor to guide action.

\paragraph{Equivariant Policy Learning in Robotics.}
Equivariance has been widely explored as an effective inductive bias for improving sample efficiency and spatial generalization in robotic manipulation~\citep{seita2021learning,huang2022equivariant}, since many manipulation tasks exhibit strong spatial geometric structure. Prior studies have introduced $\mathrm{SE}(2)$ or $\mathrm{SE}(3)$ equivariant representations into imitation learning and reinforcement learning, showing strong performance~\citep{wang2022robot,wang2022back,wang2022equivariant,zhu2026equact,gao2024riemann,yang2025equibot,wang2025equivariantdp,tie2025etseed}. However, most existing equivariant policies are designed as task-specific low-level controllers or standalone policy architectures, and thus lack the open-vocabulary semantic understanding and broad visuomotor priors of pretrained VLA models. Recent work has introduced $\mathrm{SO}(2)$-equivariance into VLA models~\citep{EquiVLA}, which only provides planar rotation equivariance. In contrast, our method introduces \SEthree-equivariant keypose guidance into pretrained VLA models for one-shot task adaptation.

\paragraph{Keypose Guidance and Hierarchical Manipulation.}
The keypose formulation was first introduced by~\citet{james2022q}, which approximates continuous manipulator trajectories using a sequence of discrete keyposes, thereby simplifying policy learning. Inspired by this idea, many robotic policies do not directly predict continuous trajectories, but instead predict sparse keyposes as high-level guidance, while a low-level motion planner executes the corresponding manipulation trajectories~\citep{james2022coarse,shridhar2023perceiver,gervet2023act3d,goyal2023rvt,goyal2024rvt,xian2023chaineddiffuser}. This hierarchical abstraction effectively shrinks the action search space and decouples long-horizon spatial planning from continuous motor control. \rev{
Recent advances further enhance spatially grounded manipulation.
SAM2Act~\citep{pmlr-v267-fang25c} incorporates SAM features into multi-view manipulation,
BridgeVLA~\citep{NEURIPS2025_5c1a8aa0} aligns multi-view inputs
with action prediction through spatial heatmaps,
and CLAP~\citep{hu2026generalizable} introduces language-aligned
3D keypoints for manipulation.
} \rev{
Nevertheless, efficiently adapting spatially grounded
manipulation policies to unseen tasks from a single
demonstration remains challenging.
} Inspired by this coarse-to-fine hierarchical paradigm, we leverage the strong geometric inductive biases of $\mathrm{SE}(3)$-equivariance to predict sparse keyposes as high-level guidance, enabling the generalist VLA model to generate fine-grained, high-frequency continuous action trajectories conditioned on this geometric prior.

\section{Method}
\label{sec:method}

\rev{Our framework aims to achieve one-shot VLA adaptation by
leveraging object-centric SE(3)-equivariant geometric priors
as guidance for a pretrained VLA policy. Specifically, it consists of two complementary components: \textbf{\equikey}, a lightweight task-specific
\SEthree-equivariant keypose predictor that learns geometric
priors from a single demonstration, and \textbf{\equikeyvla}, a pretrained keypose-conditioned VLA policy that leverages these priors for continuous action generation.} 
Given a single task demonstration, we automatically construct keypose and
object-centric supervision from the demonstration trajectory
(Section~\ref{sec:keypose_supervision}). \equikey learns to predict a sparse
sequence of task-relevant geometric keyposes from the initial RGB-D observation
(Section~\ref{subsec:se3_equivariant_keypose_sequence_predictor}).
During pretraining, \equikeyvla learns an embodiment-specific action
representation while learning to exploit geometric priors through keypose
conditioning (Section~\ref{sec:key_conditioned_vla}). For a new task, the frozen
\equikeyvla uses the keyposes predicted by \equikey as high-level geometric
guidance, while generating dense continuous actions conditioned on the latest
observation (Section~\ref{sec:scheduled_keypose_guidance}).

\begin{figure}[t]
    \centering
    \includegraphics[width=\linewidth]{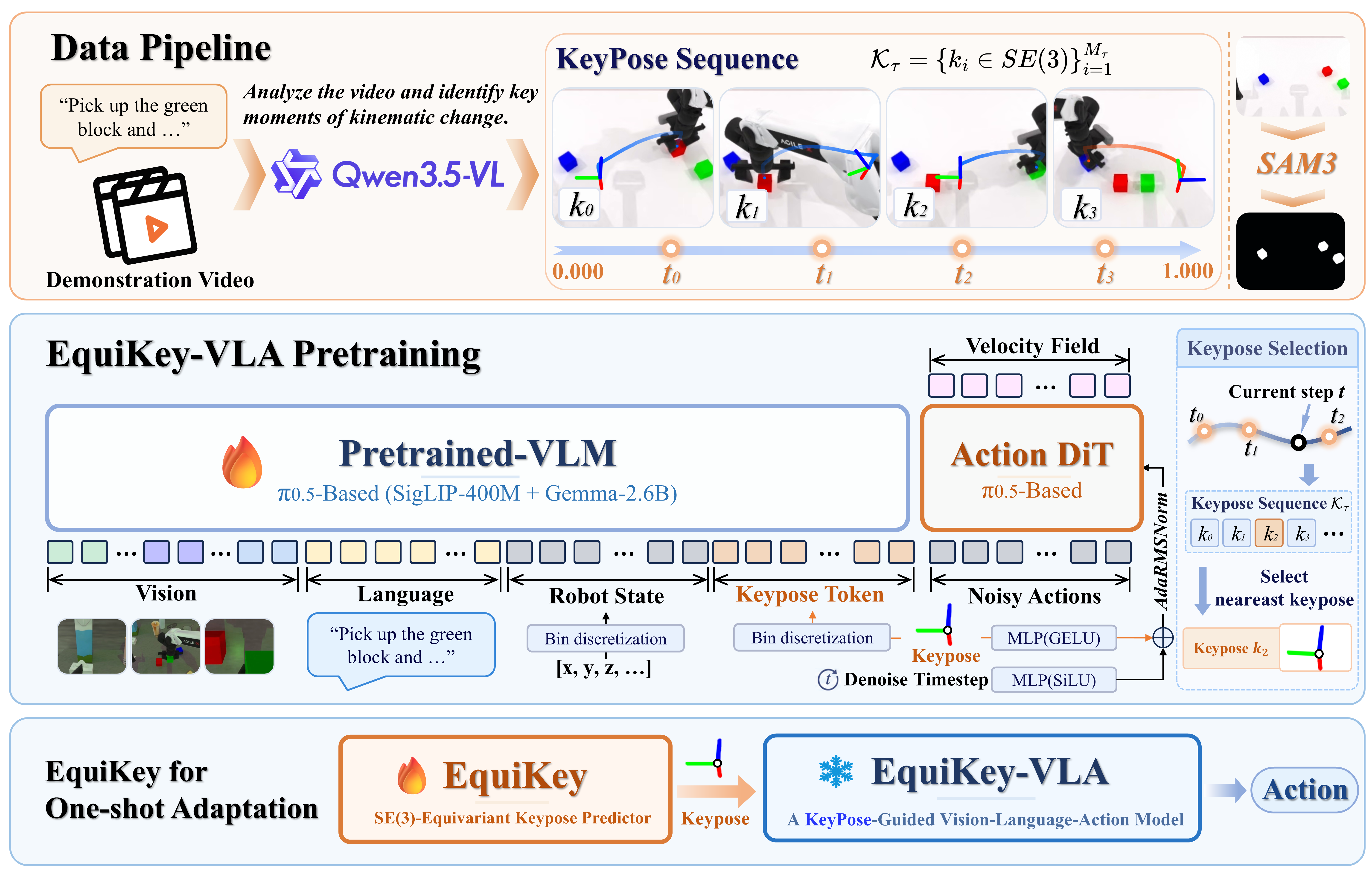}
    \caption{\textbf{Framework of the proposed method.}
    We construct keypose supervision, pretrain \equikeyvla, and adapt to a new task by training only the lightweight \equikey predictor.}
    \label{fig:method}
\end{figure}

\subsection{Automatic Construction of Keypose Supervision}
\label{sec:keypose_supervision}

\paragraph{Automatic Discovery of Keypose Sequences.}
To discover keyposes without manual effort, we employ a vision-language model
(Qwen3.5-VL-27B)~\citep{bai2025qwen3} to automatically identify critical
kinematic milestones from demonstration videos. For each collected
demonstration $\tau$, the model processes the episode video $V_\tau$ and the
corresponding instruction $\ell_\tau$ to identify key moments associated with
major kinematic transitions, such as establishing a grasp, initiating object
transport, or releasing an object. Specifically, the model extracts a sequence
of normalized relative timestamps, acting-arm indicators, and the corresponding
stage-relevant manipulation objects, denoted as
\begin{equation}
    \mathcal{A}_\tau
    =
    \{(r_i,b_i,n_i)\}_{i=1}^{M_\tau},
    \label{eq:keypose_annotation}
\end{equation}
where $r_i\in[0,1]$ denotes the normalized timestamp,
$b_i\in\{\texttt{left},\texttt{right},\texttt{dual}\}$ denotes the acting arm,
and $n_i$ denotes the manipulation object associated with the corresponding
stage. Prompt constraints enforce a structured machine-readable format,
requiring at least two key moments per episode and guaranteeing the inclusion
of the task completion state. Further details on the prompt design and
structured annotation format are provided in
Appendix~\ref{app:keypose_discovery}.

Each predicted timestamp is aligned with the synchronized robot
end-effector trajectory to obtain the corresponding keypose. The resulting
sequence
\begin{equation}
    \mathcal{K}_\tau
    =
    \{k_i \in SE(3)\}_{i=1}^{M_\tau}
\end{equation}
captures the task-relevant critical kinematic configurations demonstrated
throughout the episode. The normalized timestamp $r_i$ is retained for
temporal scheduling during deployment (Section~\ref{sec:scheduled_keypose_guidance}), while the acting-arm label $b_i$ is
retained as an auxiliary mask during policy conditioning (Section~\ref{sec:keypose_token_conditioning}).

\paragraph{Object-Centric Visual Supervision.}
After obtaining the keypose sequence, we group consecutive keyposes associated
with the same object name $n_i$ into an object-bound stage. Specifically, let
$\mathcal{I}_j$ denote the contiguous set of keypose indices in the $j$-th
stage, such that $n_i=n^{(j)}$ for all $i\in\mathcal{I}_j$, where $n^{(j)}$
denotes the manipulation object associated with that stage. The corresponding
keypose subsequence is
\begin{equation}
    \mathcal{K}_\tau^{(j)}
    =
    \{k_i \in SE(3) \mid i\in\mathcal{I}_j\}.
    \label{eq:object_bound_stage}
\end{equation}
To construct object-centric supervision for \equikey, we use SAM3~\citep{carion2026sam} to
automatically segment the corresponding object from the initial image of each
training demonstration, with $n^{(j)}$ provided as the text prompt. We then
lift the initial RGB-D observation into a colored point cloud
$\mathcal{P}=\{(x_m,f_m)\}_{m=1}^{N}$ and project the soft segmentation mask
onto the sampled 3D points, yielding a soft segmentation score
$w_m^{(j)}\in[0,1]$ for each point $x_m$. We normalize these scores into an
object-centric soft distribution as
\begin{equation}
    \tilde{w}_m^{(j)}
    =
    \frac{(w_m^{(j)}+\epsilon)^\kappa}
    {\sum_{m'=1}^{N}(w_{m'}^{(j)}+\epsilon)^\kappa},
    \label{eq:object_prior}
\end{equation}
which serves as a training-only object-centric prior for the global score
field of \equikey.

\subsection{\equikey: Hierarchical SE(3)-Equivariant Keypose Prediction}
\label{subsec:se3_equivariant_keypose_sequence_predictor}

Given the colored point cloud $\mathcal{P}$ reconstructed from the initial
RGB-D observation, \equikey predicts one keypose subsequence for each
object-bound stage. Inspired by the scalar-relevance and equivariant-pose
decomposition of RiEMann~\citep{gao2024riemann}, \equikey separates
stage-relevant localization from geometric pose prediction. Unlike RiEMann,
its local branch performs hierarchical region reasoning and jointly predicts
an ordered keypose subsequence. We denote the global score model by
$\mathcal{S}_\theta$ and the local pose model by $\mathcal{F}_\phi$; their
interface is
\begin{equation}
    \mathbf{s}^{(j)}=\mathcal{S}_\theta(\mathcal{P},j),
    \qquad
    (\mathcal{P}^{(j)}_{\mathrm{loc}},\mathbf{c}^{(j)})
    =
    \mathcal{C}(\mathcal{P},\mathbf{s}^{(j)}),
    \qquad
    \{(\hat{\delta}_i,u_i,v_i)\}_{i\in\mathcal{I}_j}
      =\mathcal{F}_\phi(\mathcal{P}^{(j)}_{\mathrm{loc}},j),
    \label{eq:equikey_pipeline}
\end{equation}
where $\mathcal{C}$ denotes deterministic score normalization, support
selection, cropping, and centering.

\begin{figure}[t]
    \centering
    \includegraphics[width=\linewidth]{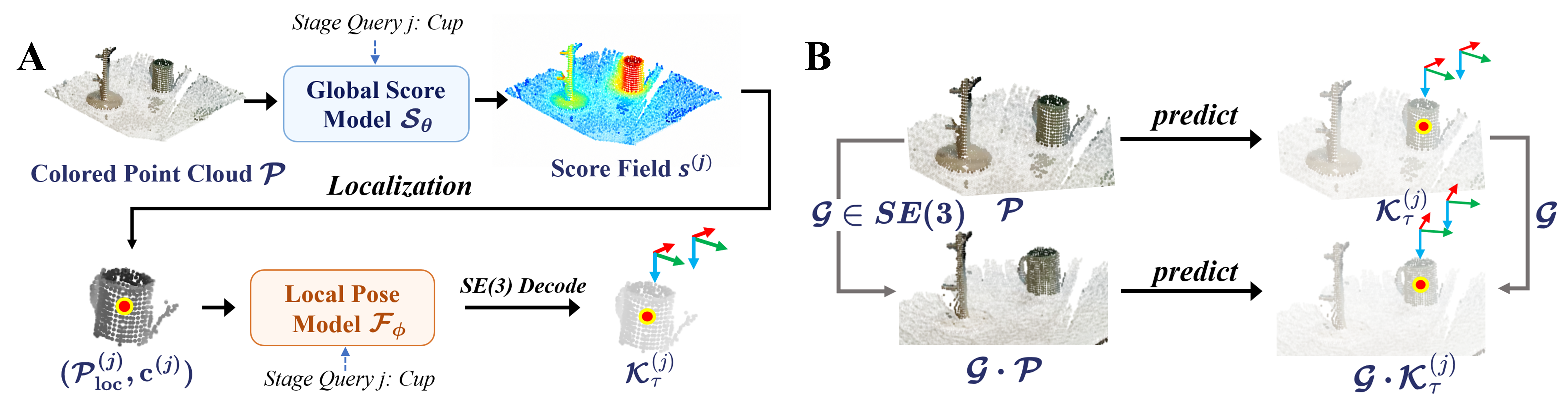}
    \caption{\textbf{Pipeline and equivariance of \equikey.}
    \equikey predicts keypose sequences from the initial RGB-D observation (A) and preserves \SEthree-equivariance under rigid transformations (B).}
    \label{fig:equikey_pipeline}
\end{figure}

\paragraph{Global score model.}
The \SEthree-Transformer score model~\citep{fuchs2020se} processes a
voxelized radius graph of $\mathcal{P}$ and produces the stage-conditioned
scalar field $\mathbf{s}^{(j)}=(s_1^{(j)},\ldots,s_N^{(j)})$. The scores are
normalized over the selected support to obtain an object-centric center
$\mathbf{c}^{(j)}$ and to crop the corresponding local geometry
$\mathcal{P}^{(j)}_{\mathrm{loc}}$. One score field is shared by all keypose
slots in the same stage because it localizes their common manipulation object.

\paragraph{Local pose model.}
The local crop is centered at $\mathbf{c}^{(j)}$ and encoded using vector
neurons~\citep{deng2021vector}. Point features are pooled into region tokens,
and hierarchical relation attention models interactions between object parts.
Its attention weights are computed from rotation-invariant scalars, while its
values and relative-position messages remain equivariant vectors. The pooled
descriptor is routed through stage-conditioned heads that jointly predict a
translation offset $\hat{\delta}_i$ and two rotation vectors $u_i,v_i$ for
each $i\in\mathcal{I}_j$. They are decoded as
\begin{equation}
    \hat{R}_i=\operatorname{IMGS}(u_i,v_i),
    \qquad
    \hat{t}_i=\mathbf{c}^{(j)}+\hat{\delta}_i,
    \qquad
    \hat{k}_i=
    \begin{bmatrix}\hat{R}_i&\hat{t}_i\\0&1\end{bmatrix}
    \in\mathrm{SE}(3).
    \label{eq:keypose_prediction}
\end{equation}
Here, $\operatorname{IMGS}$ denotes the Iterative Modified Gram--Schmidt orthonormalization~\citep{zhou2019continuity}. The decoded poses form the stage-level subsequence
$\hat{\mathcal{K}}_\tau^{(j)}=\{\hat{k}_i\mid i\in\mathcal{I}_j\}$.

Additional architectural details and training specifications of both the global score model and the local pose model are provided in Appendix~\ref{sec:app_model_architecture}.

\paragraph{Training and equivariance.}
We first train $\mathcal{S}_\theta$ with the object-centric soft supervision
constructed above, then freeze it and train $\mathcal{F}_\phi$ with keypose
and relative-transform objectives. The supervision prior is absent at
inference. Conditional on corresponding discretized geometry, scalar scores
are preserved at corresponding transformed points and the resulting center
transforms with the point cloud. The centered pose model is rotation
equivariant and restores translation through $\mathbf{c}^{(j)}$. Thus a rigid
transformation of the observed geometry induces the same transformation of
the predicted keyposes. Formal statements, assumptions, and proofs of equivariance are given
in Appendix~\ref{app:se3_equivariance}.

The stage-wise subsequences are concatenated in their annotated temporal
order. During execution, the scheduling module selects one active keypose from
this sequence at each timestep and supplies it to \equikeyvla as geometric
guidance.

\subsection{\equikeyvla: Keypose-Conditioned VLA Policy}
\label{sec:key_conditioned_vla}

\paragraph{Unified State-Action-Keypose Representation.}
To enable VLA models to better share representations across the state, action,
and keypose spaces, we adopt a unified 20-dimensional representation for the
robot state $s_t$, action $a_t$, and keypose condition. Specifically, for each arm,
the representation consists of: (1) the absolute Cartesian end-effector (EEF)
position $\mathbf{p}\in\mathbb{R}^3$, (2) the absolute EEF orientation $\mathbf{r}\in\mathbb{R}^6$ using the Rotate6D
representation, and (3) the gripper state
$g\in[0,1]$, resulting in a 10-dimensional vector per arm.

\equikey predicts the active-arm geometric keypose $\hat{k}_i\in SE(3)$. We denote
its corresponding full policy-side representation at timestep $t$ as
$\tilde{k}_{t,i}\in\mathbb{R}^{20}$, \rev{constructed from the current robot state
$s_t$ by replacing the EEF pose of the acting arm indicated by $b_i$
with the \equikey prediction},
while retaining the remaining state components, including the inactive-arm
pose and gripper states, from the current observation. For notational
simplicity, we use $k_t^\star$ to denote the resulting 20-dimensional active
keypose condition in the following VLA conditioning and execution equations.

\paragraph{Keypose Token Conditioning.}
\label{sec:keypose_token_conditioning}
We choose \pio~\citep{black2025pi_} as the base VLA model, which is built on a
PaliGemma-based~\citep{beyer2024paligemma} mixture-of-transformers (MoT)
architecture consisting of an understanding expert and an action expert.
The understanding expert consists of a PaliGemma-2B backbone that processes
the current images, task instruction, and robot state to extract semantic and
contextual information. The action expert is implemented using a
PaliGemma-300M backbone to generate action chunks through flow matching.
To incorporate object-level geometric guidance, we investigate injecting
keyposes into the understanding expert, the action expert, and both via
dual-stream conditioning.

For injection into the understanding expert, we extend the original prefix
textual prompt from
``Task: \{$\ell_\tau$\}, State: \{$s_t$\}; Action:''
to
``Task: \{$\ell_\tau$\}, State: \{$s_t$\}, Keypose: \{$k_t^\star$\}; Action:'',
where $k_t^\star$ denotes the active keypose selected at timestep $t$ by the
scheduling mechanism described in
Section~\ref{sec:scheduled_keypose_guidance}.
To align with the robot-state encoding scheme of \pio, each keypose is
normalized using the corresponding 1\% and 99\% quantile statistics and then
discretized into 256 uniformly spaced bins before being serialized into the
prompt.

For the action expert, inspired by conditioning techniques used in controllable
diffusion transformers~\citep{dhariwal2021diffusion,peebles2023scalable}, we
project the normalized active keypose through a masked MLP and add it to the
denoising time embedding, which further modulates the AdaRMSNorm layers in the
Transformer blocks of the action expert. Specifically, let
$\bar{k}_t^\star$ denote the normalized active keypose,
$m_t^k\in\{0,1\}$ its validity mask, and $e_\lambda$ the denoising time
embedding at flow time $\lambda$. The AdaRMSNorm condition is computed as
\begin{align}
    \tilde{e}_{\lambda,t}
    &=
    e_\lambda
    +
    m_t^k E_k(\bar{k}_t^\star),
    \label{eq:keypose_adarms_condition}
    \\
    \operatorname{AdaRMSNorm}_d(h_d;\tilde{e}_{\lambda,t})
    &=
    \operatorname{RMSNorm}(h_d)
    \odot
    \left(\mathbf{1}+\gamma_d(\tilde{e}_{\lambda,t})\right)
    +
    \beta_d(\tilde{e}_{\lambda,t}),
    \label{eq:keypose_adarms_modulation}
\end{align}
where $E_k$ is an MLP that projects the keypose into the hidden dimension of
the action expert, and $\gamma_d$ and $\beta_d$ are learned modulation
functions for the $d$-th Transformer block. When no valid keypose is
available, $m_t^k=0$, and $\tilde{e}_{\lambda,t}=e_\lambda$, reducing the
conditioning to the original time embedding.

Based on ablation findings, we select conditioning solely on the understanding
expert as our primary model configuration. Further architectural details are
provided in Appendix~\ref{app:architecture}.

\paragraph{Robust Conditioning via Modality Dropout.}
During training, we apply random condition dropout to prevent the policy from
over-relying on any single conditioning signal. Specifically, with probability
$p_k=0.1$, the keypose condition is removed by omitting the Keypose field from
the textual prompt. Independently, with probability $p_{vl}=0.1$, the
visual-language condition is dropped by replacing the input images with
zero-valued images and the task instruction with an empty string. This training
strategy encourages the policy to remain robust when geometric or
visual-language cues are partially unavailable or unreliable.

\subsection{Time-Scheduled SE(3)-Equivariant Keypose Guidance for VLA Execution}
\label{sec:scheduled_keypose_guidance}

During task execution, we combine the SE(3)-equivariant keypose predictor with
the keypose-conditioned VLA policy through a time-based scheduling mechanism.
Given the initial scene observation $o_0$, \equikey is executed once to predict
the ordered task-level keypose sequence
$\hat{\mathcal{K}}_\tau
=\{\hat{k}_i\in SE(3)\}_{i=1}^{M_\tau}$,
where each predicted keypose $\hat{k}_i$ is associated with the normalized
timestamp $r_i\in[0,1]$ obtained from the demonstration annotation process.

During execution, the normalized timestamps are mapped to the expected task
horizon $T_\tau$, estimated as the average trajectory length observed during
data collection for task $\tau$. At timestep $t$, we define the normalized
execution progress and select the next scheduled keypose index as
\begin{equation}
    \rho_t
    =
    \min\left(\frac{t}{T_\tau},1\right),
    \qquad
    \sigma(t)
    =
    \min\left\{
        i \mid \rho_t \leq r_i
    \right\}.
    \label{eq:keypose_schedule}
\end{equation}
The corresponding active keypose condition is
$k_t^\star=\tilde{k}_{t,\sigma(t)}$, with the final keypose retained once the
execution progress reaches the last scheduled timestamp.

At timestep $t$, the VLA acts as a low-level policy conditioned on the current
observation, task instruction, and active keypose:
\begin{equation}
    a_t
    \sim
    \pi_\theta
    \left(
        \cdot
        \mid
        o_t,\ell_\tau,k_t^\star
    \right).
    \label{eq:scheduled_keypose_policy}
\end{equation}
\equikey therefore provides a temporally scheduled sequence of geometric
targets, while the VLA translates each active target into continuous actions
using the latest observation.

\section{Experiments}
\label{sec:experiments}

In this section, we conduct both simulation and real-world experiments to evaluate the effectiveness of our proposed \equikey and \equikeyvla. Our experiments are designed to address
three questions: (1) Can \equikeyvla enable effective one-shot adaptation to
unseen tasks compared with strong baselines? (2) Does \SEthree-equivariant
keypose guidance improve spatial generalization under distribution shifts?
(3) How do keypose prediction quality and different conditioning strategies
affect downstream policy performance?







\begin{table*}[t]
\centering
\caption{
\textbf{Main results on RoboTwin 2.0 simulation.}
We report the average success rate (\%) across 10 OOD tasks. Detailed per-task results are provided in Appendix~\ref{tab:oneshot_per_task_results} and Table~\ref{tab:ood_per_task_results}.
}
\label{tab:robotwin_main_results}

\small
\setlength{\tabcolsep}{6.0pt}
\renewcommand{\arraystretch}{1.12}

\begin{tabular}{@{}l c c c cc@{}}
\toprule
\textbf{Method}
& \textbf{Data Protocol}
& \textbf{VLA Updated?}
& \textbf{Adapt. Params.}
& \textbf{OOD Easy}
& \textbf{OOD Hard} \\
\midrule

$\pi_0$
& Mixed
& --
& --
& 27.1 & 24.4 \\

\rowcolor{gray!5}
$\pi_{0.5}$
& Mixed
& --
& --
& 34.6 & 32.3 \\

X-VLA
& Mixed
& --
& --
& 30.3 & 29.2 \\

\midrule

$\pi_{0.5}$ + FLA
& 1 demo
& Yes
& 4.7M
& 36.6 & 41.8 \\

$\pi_{0.5}$ + FTM
& 1 demo
& Yes
& 4K
& 43.2 & 40.7 \\

\rowcolor{gray!5}
$\pi_{0.5}$ + LoRA
& 1 demo
& Yes
& 467M
& \underline{50.6} & \underline{43.3} \\

\midrule

\rowcolor{blue!10}
\textbf{Ours}
& 1 demo
& No
& 3M
& \textbf{77.1} & \textbf{76.9} \\

\bottomrule
\end{tabular}
\end{table*}

\subsection{Simulation Experiments}
\paragraph{Setup.} We evaluate the proposed method on the RoboTwin 2.0 benchmark~\citep{chen2025robotwin}, which contains 50 diverse bimanual manipulation tasks with \rev{independently randomized object poses and diverse scene configurations}. For each task, the benchmark provides 50 demonstrations collected in clean scenes and 500 demonstrations collected under extensive scene randomization. To evaluate one-shot task adaptation, we randomly select 40 tasks for shared VLA training as the in-distribution (ID) split and reserve the remaining 10 tasks as the out-of-distribution (OOD) split (see Appendix~\ref{app:task_split}). For each OOD task, only one demonstration is provided for task-specific adaptation.
\equikeyvla trains a lightweight SE(3)-equivariant keypose predictor from this demonstration while keeping the shared VLA policy frozen.
We report the average Success Rate (SR) over 100 evaluation rollouts per task under both Easy and Hard settings.

\paragraph{Baselines.}
We compare against $\pi_0$, \pio, and X-VLA~\citep{black2410pi0,black2025pi_,zheng2025x}, trained on the mixed dataset containing the 40 ID tasks and one demonstration from each OOD task.
We further include task-specific one-shot adaptation baselines based on \pio: LoRA, FLA, and FTM~\citep{li2026vla}.
All one-shot methods use exactly the same single demonstration. \rev{All methods have access to the same training data pool, ensuring a fair comparison.}

\paragraph{Results.}
As shown in Table~\ref{tab:robotwin_main_results}, existing VLA baselines exhibit limited generalization to OOD tasks, with the strongest baseline, \pio, achieving only 34.6\%/32.3\% on OOD Easy/Hard.
Task-specific one-shot adaptation improves performance, with \pio+LoRA reaching 50.6\%/43.3\%.
In comparison, \equikeyvla achieves 77.1\%/76.9\%, outperforming the strongest one-shot baseline by 26.5\%/33.6\% while keeping the VLA frozen.
These results demonstrate the effectiveness of SE(3)-equivariant keypose guidance for one-shot adaptation to novel tasks.

\begin{figure}[t]
    \centering
    \includegraphics[width=\linewidth]{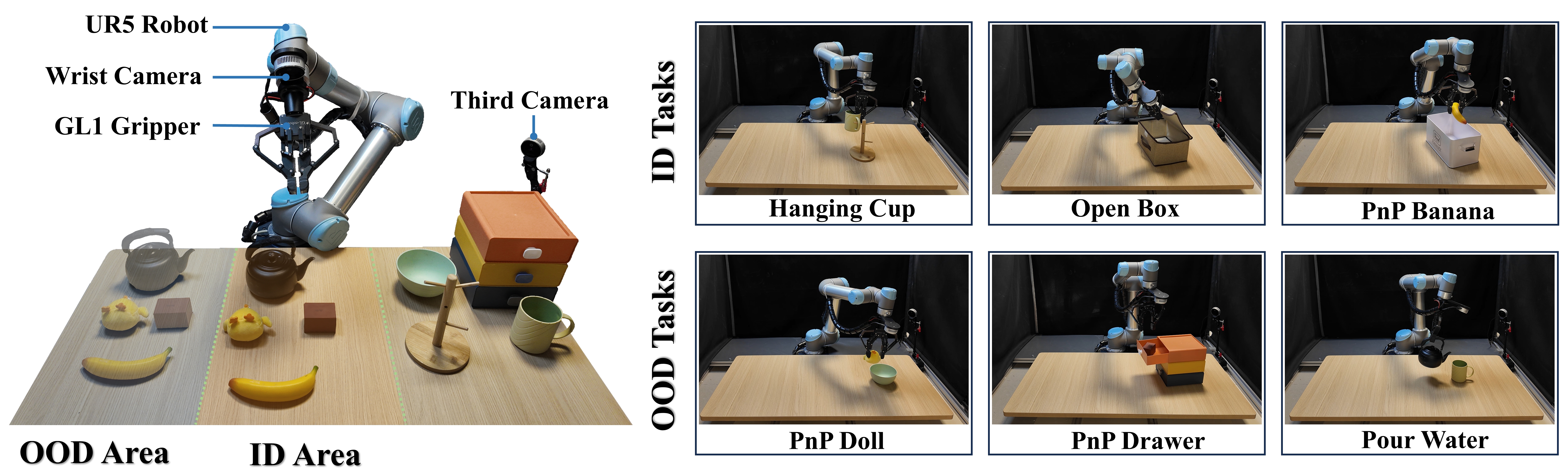}
    \caption{\textbf{Real-world experimental setup.}
    The left panel shows the hardware platform and the ID/OOD areas.
    The right panel shows the three ID tasks and three OOD tasks.
    All demonstrations are collected in the ID area, while evaluation is
    conducted in both the ID/OOD areas.}
    \label{fig:real_exp}
\end{figure}

\subsection{Real-world Experiments}

\paragraph{Setup.}
We further evaluate \equikeyvla on a real-world robotic platform consisting of
a UR5 arm equipped with a parallel-jaw gripper and two RealSense L515 cameras.
We consider six manipulation tasks: \textit{1) Hanging Cup};
\textit{2) Open Box}; \textit{3) PnP Banana}; \textit{4) PnP Doll};
\textit{5) PnP Drawer}; \textit{6) Pour Water}. Tasks 1--3 are used as the
task in-distribution (\textbf{Task-ID}) split, with 50 demonstrations collected
for each task. Tasks 4--6 are treated as the task out-of-distribution
(\textbf{Task-OOD}) split, where only one demonstration is collected for each
task to evaluate one-shot adaptation.

Orthogonally, each task is evaluated under two spatial settings. In the
\textbf{Area-ID} setting, objects are initialized within the spatial
distribution covered by the demonstrations, whereas \textbf{Area-OOD}
evaluates held-out workspace regions outside the demonstrated spatial
distribution. VLA baselines are trained on the pooled dataset across all tasks,
whereas our method trains the \SEthree-equivariant keypose predictor using only
the one-shot OOD demonstration without fine-tuning the VLA backbone. More
details of the real-world setup are provided in
Appendix~\ref{app:real_world_setup}.



\paragraph{Results.}
Table~\ref{tab:real_world_results} reports real-world success rates under
task-level and spatial distribution shifts. The VLA baselines achieve high
success rates only in the fully in-distribution setting,
where the strongest baseline \pio reaches 93.3\%. Once objects move outside
the demonstrated spatial distribution, performance drops sharply: on the same
Task-ID tasks, the best baseline falls to 13.3\% in Area-OOD, while X-VLA
fails entirely. One-shot adaptation to Task-OOD is limited for the
baselines, with the best performance reaching only 18.3\%.

In contrast, \equikeyvla achieves 90.0\% on Area-ID and retains 66.7\% success
on Area-OOD for the Task-ID tasks, demonstrating substantially stronger spatial
generalization. For one-shot Task-OOD adaptation, the strongest baseline
achieves only 18.3\%, whereas \equikeyvla reaches 73.3\%, an improvement of
55.0\% while keeping the VLA backbone frozen. Overall,
\equikeyvla achieves 78.3\% on Task-ID and 73.3\% on Task-OOD, demonstrating
that \SEthree-equivariant keypose guidance improves spatial generalization
while enabling data-efficient adaptation to novel tasks.

\begin{table*}[t]
\centering
\caption{
\textbf{Real-world evaluation results.}
We report average success rates (\%) under task-level and spatial distribution shifts.
For Task-ID, Area-ID and Area-OOD are each evaluated over 10 rollouts per task.
For Task-OOD, each task is evaluated over 20 rollouts.
}
\label{tab:real_world_results}

\small
\setlength{\tabcolsep}{8pt}
\renewcommand{\arraystretch}{1.15}

\begin{tabular}{@{}lccccccc@{}}
\toprule
\textbf{Setting}
& $\bm{\pi_0}$
& $\bm{\pi_{0.5}}$
& X-VLA
& FLA
& FTM
& LoRA
& \textbf{Ours} \\
\midrule

Task-ID
& 48.3
& 51.7
& 36.7
& 50.0
& 50.0
& 53.3
& \textbf{78.3} \\

\quad + Area-ID
& 90.0
& \textbf{93.3}
& 73.3
& 90.0
& 86.7
& \textbf{93.3}
& 90.0 \\

\quad + Area-OOD
& 6.7
& 10.0
& 0.0
& 10.0
& 13.3
& 13.3
& \textbf{66.7} \\

\midrule

Task-OOD
& 10.0
& 11.7
& 3.3
& 15.0
& 15.0
& 18.3
& \textbf{73.3} \\

\bottomrule
\end{tabular}
\end{table*}

\subsection{Ablation Study and Robustness Analysis}
\label{sec:ablation}

\begin{wraptable}{r}{0.52\textwidth}
\vspace{-1.3em}
\centering
\caption{\textbf{Ablation study.}
Average success rate (\%) over the 10 OOD tasks of RoboTwin 2.0.}
\label{tab:ablation_results}

\small
\setlength{\tabcolsep}{4pt}
\renewcommand{\arraystretch}{1.15}

\begin{tabular}{lcc}
\toprule
\textbf{Variant} & \textbf{OOD Easy} & \textbf{OOD Hard} \\
\midrule
Oracle              & 85.7 & 84.1 \\
\rowcolor{blue!10}
\textbf{Ours}       & \textbf{77.1} & \textbf{76.9} \\
Non-equivariant     & 42.1 & 40.8 \\
\midrule
Dual Stream         & 73.8 & 75.4 \\
Action Expert       & 59.7 & 61.4 \\
w/o Keypose         & 34.6 & 32.3 \\
w/o Dropout         & 72.7 & 71.1 \\
\midrule
Reach Scheduler     & 61.3 & 59.0 \\
Interp. Planning    & 55.6 & 53.5 \\
\bottomrule
\end{tabular}
\vspace{-0.8em}
\end{wraptable}

\paragraph{Predicted vs. Oracle Keypose Guidance.}
To evaluate the effectiveness of predicted keypose guidance, we compare \equikeyvla using our predicted keyposes against oracle variant. \rev{The oracle variant uses keyposes extracted from expert
demonstrations through automatic VLM annotations, serving
as a reference rather than a strict upper bound.} As shown in Table~\ref{tab:ablation_results},
the oracle variant achieves 85.7\% and 84.1\% on
OOD Easy and OOD Hard, respectively, compared with
77.1\% and 76.9\% using predicted keyposes.
These results provide a reference for assessing
keypose guidance.

\paragraph{Ablation on SE(3)-Equivariant Keypose Prediction.}
\rev{To investigate the contribution of SE(3)-equivariance to spatial
generalization, we replace \equikey with a non-equivariant
point transformer-based predictor.
Both variants use identical one-shot keypose supervision
and data augmentation, while keeping the pretrained VLA
and temporal scheduler unchanged.
As shown in Table~\ref{tab:ablation_results},
the non-equivariant variant achieves 42.1\%/40.8\% success rates
on OOD Easy/Hard, compared with 77.1\%/76.9\% for \equikey. These results demonstrate that SE(3)-equivariance is a crucial
component of our framework for effective one-shot task adaptation. More details are provided in Appendix~\ref{app:ablation_details}}

\paragraph{Ablation on Keypose Conditioning Strategies.}
We investigate how different keypose conditioning strategies affect one-shot adaptation on the OOD tasks. Removing keypose guidance entirely reduces the model to the standard \pio baseline, resulting in a performance drop from
77.1\% to 34.6\% (-42.5\%). We further compare the proposed understanding-expert conditioning with alternative dual-stream and action-expert conditioning strategies. The results show that injecting the keypose through the understanding expert provides the most effective interface for incorporating geometric guidance into the pretrained VLA. Finally, removing random modality dropout causes a performance drop from 77.1\% to 72.7\% (-4.4\%), as it impairs the policy's resilience when visual observations or geometric cues are partially degraded.

\paragraph{Ablation on Scheduling and Control.}
We further investigate the roles of keypose scheduling and the VLA policy.
Replacing our time-based scheduler with a reach-based scheduler reduces performance from 77.1\%/76.9\% to 61.3\%/59.0\% on OOD Easy/Hard.
Directly interpolating between predicted keyposes without the VLA further yields 55.6\%/53.5\%, suggesting that sparse geometric targets alone are insufficient for robust manipulation.
The VLA enables adjustment of the intermediate execution based on current observations, rather than mechanically tracking an interpolated trajectory between keyposes.
To complement these downstream ablations, we also evaluate the geometric accuracy of the predicted keyposes.
More details are provided in Appendix~\ref{app:ablation_details}.

\section{Conclusion}
\label{sec:conclusion}

In this paper, \rev{we introduced a novel framework that incorporates \SEthree-equivariant geometric guidance from \equikey} into pre-trained Vision-Language-Action (VLA) models for one-shot task adaptation. \rev{The lightweight, task-specific \equikey predictor learns
object-centric geometric priors from a single demonstration,
and its predicted keyposes guide the frozen \equikeyvla.} Extensive evaluations on the RoboTwin 2.0 and real-world robotic tasks demonstrate strong generalization to
out-of-distribution (OOD) settings, improving the strongest VLA baseline by
up to 44.6\% in simulation and achieving 73.3\% success on
real-world one-shot Task-OOD tasks. These results highlight the potential of
combining \SEthree-equivariant geometric inductive biases with pretrained VLA
models for generalizable and sample-efficient robotic manipulation.


\paragraph{Limitations.}
Despite its effectiveness, \ours has several limitations. \equikey predicts
the keypose sequence only once from the initial observation, resulting in
semi-open-loop high-level guidance that cannot adapt to substantial scene
changes during execution. Sparse keypose guidance may also be insufficient for
highly dynamic, deformable, or contact-rich tasks. Moreover, the underlying VLA
is not strictly \SEthree-equivariant, and our evaluations remain limited in
scale. Future work could explore closed-loop keypose re-prediction and
end-to-end equivariant VLA architectures.

\subsection*{AI use statement}
Generative AI tools and coding agents were utilized for manuscript polishing, including proofreading, grammar correction, and stylistic refinements, as well as for assisting with code implementation and refactoring. All core research ideas, mathematical formulations, algorithmic designs, experimental methodologies, and analytical conclusions were independently conceived by the authors. All AI-assisted text and code were carefully reviewed and verified by the authors, who take full responsibility for the content of this work.

\subsection*{Ethics statement}
This research utilizes publicly available benchmark datasets released under appropriate open-source licenses, alongside additional data collected by the authors. No human subject studies were involved, and no personally identifiable information, sensitive, or harmful data was collected. All physical robotic experiments were conducted in compliance with standard institutional safety protocols for academic research.

\subsection*{Reproducibility statement}
Our code and model weights are publicly available at
\url{https://ycsh15151.github.io/EquiKey-Page}. Detailed model architectures are provided in Appendix~\ref{sec:app_model_architecture} and ~\ref{app:architecture}.
The simulation setup and RoboTwin 2.0 evaluation details are provided in
Appendix~\ref{app:task_split}, while the real-world experimental setup and
task details are provided in Appendix~\ref{app:real_world_setup}.

\subsubsection*{Acknowledgments}
This work was supported in part by the Zhejiang
Provincial Natural Science Foundation of China
under Grant No.~LD26F050001,
the ``Pioneer'' and ``Leading Goose'' R\&D Programs
of Zhejiang Province under Grant No.~2025C01072,
and the National Natural Science Foundation of China Youth Program under Grant No. 52305037.  

\bibliography{EquiKey}
\bibliographystyle{iclr2027_conference}

\appendix
\clearpage
\section{Keypose Annotation}
\label{app:keypose_discovery}

\vspace{0.1cm}
\begin{tcolorbox}[
    title={Prompt for Keypose Annotation},
    colback=white,
    colframe=black!75,
    fonttitle=\bfseries,
    breakable,
    pad at break*=1mm 
]
\small
\textbf{System Content:} \\
You are an expert video analyst for robot manipulation tasks. Your task is to analyze a sequence of frames and identify the critical moments of kinematic change with the manipulation object associated with each moment.

\vspace{0.2cm}
\textbf{User Content:}\\
Task description: {\texttt{\footnotesize \{task\_description\}}}. This is a robotic manipulation task. Analyze the video and extract the critical moments. You MUST autonomously identify the critical moments of kinematic change, such as the gripper closing to grasp an object, or placing an object onto a surface. Rules:
\begin{enumerate}[label=\arabic*., leftmargin=*]
    \item Timestamps MUST be unquoted floats (e.g., 0.748) with exactly three decimal places, representing the relative time from 0.000 to 1.000.
    \item You MUST generate at least two keyframes (the 'keyframes' list must contain 2 or more items).
    \item For 'arm', identify the acting arm. You MUST strictly use one of these string values: "left", "right", or "dual".
    \item For 'object', specify the manipulation object
    associated with the corresponding key moment using a concise object name.
\end{enumerate}
\vspace{0.1cm}
Respond ONLY with a valid JSON strictly matching this format:
\begin{footnotesize}
\begin{verbatim}
"key_moments": [
  {
    "timestamp": <FLOAT>,
    "arm": "<left_or_right_or_dual>",
    "object": "<manipulation_object>"
  },
  {
    "timestamp": <FLOAT>,
    "arm": "<left_or_right_or_dual>",
    "object": "<manipulation_object>"
  },
  ...
]
\end{verbatim}
\end{footnotesize}
\end{tcolorbox}

To automatically obtain critical kinematic keyposes without manual effort, we
leverage Qwen3.5-VL-27B~\citep{bai2025qwen3} as an offline video annotator.
The VLM takes the episode video frames and the corresponding task instruction
as input, and outputs a structured JSON dictionary containing the acting-arm
designations, manipulation object names, and normalized relative completion
timestamps (ranging from $0.000$ to $1.000$) for key kinematic milestones.
Each predicted timestamp is then aligned with the synchronized
robot end-effector trajectory to extract the corresponding robot keypose. The
complete system prompt is presented in the box above.

\begin{figure}[t]
    \centering
    \includegraphics[width=\linewidth]{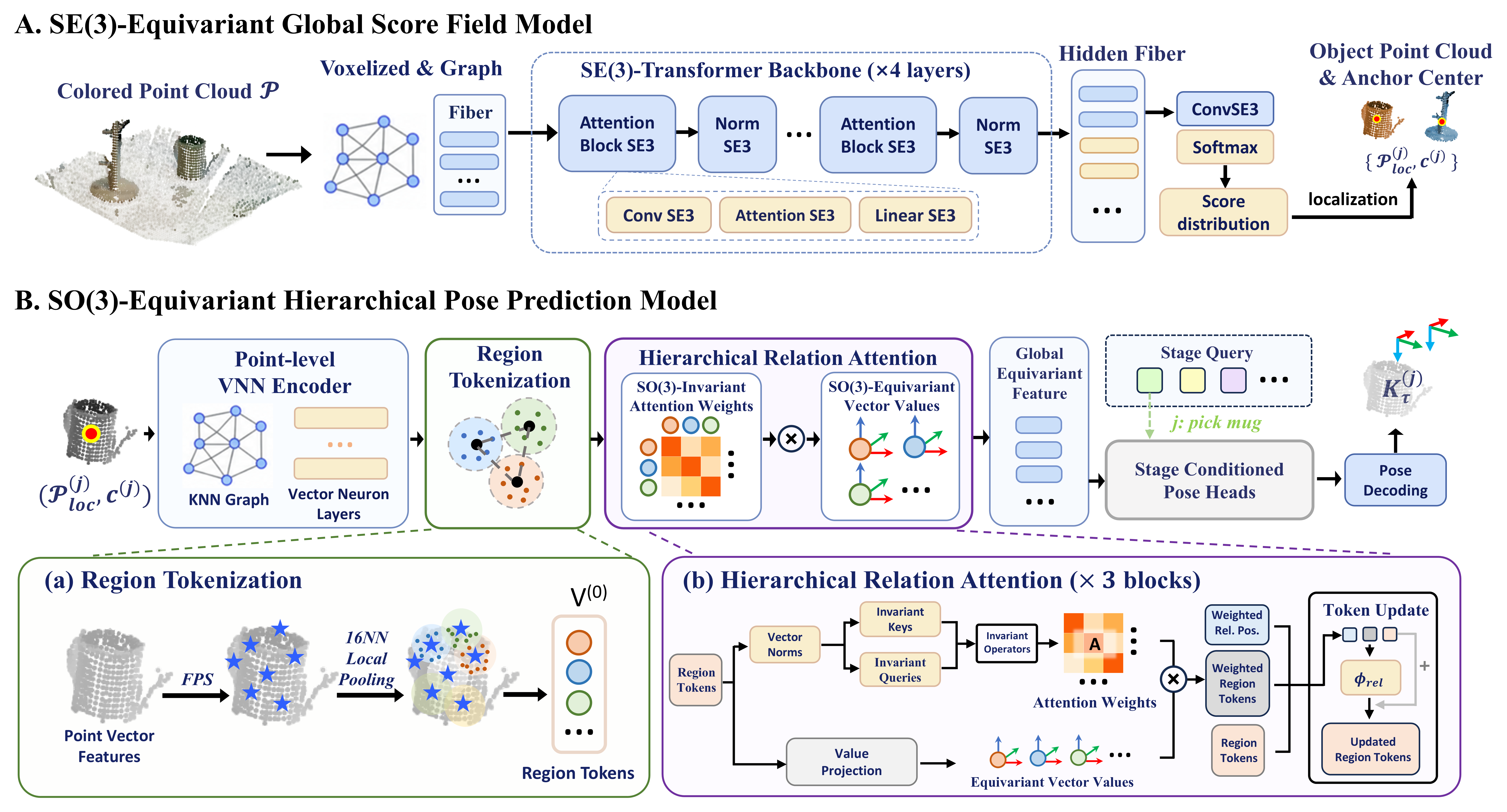}
    \caption{Overview of the EquiKey architecture. (A) The global
SE(3)-equivariant score field localizes the task-relevant object and determines
the crop center. (B) The local SO(3)-equivariant pose network encodes the
object point cloud, constructs region tokens, performs hierarchical relation
attention, and predicts stage-conditioned keyposes. Insets (a) and (b) detail
region tokenization and invariant-gated equivariant relation attention.}
\label{fig:equikey_architecture}
\end{figure}

\section{EquiKey Architecture and Implementation Details}
\label{sec:app_model_architecture}

We decompose the model into a global score field for semantic localization and
a local hierarchical pose network for geometric keypose prediction. The full
architecture is summarized in Fig.~\ref{fig:equikey_architecture}: panel A
shows global score-field localization, while panel B shows local pose
prediction and its two expanded geometric reasoning modules.

\subsection{SE(3)-Equivariant Global Score Field}
\label{sec:score_field}

\paragraph{Input graph.}
Given a global point cloud
$\mathcal{P}=\{(x_m,f_m)\}_{m=1}^{N}$, the spatial
coordinates $x_m\in\mathbb{R}^3$ define the graph geometry, while
$f_m\in\mathcal{V}_0^{\oplus3}$ contains RGB values. RGB channels
are treated as type-0 scalars because a spatial rotation changes point
positions but not their colors.
We first voxelize the input at a resolution of $1\,\mathrm{cm}$ and construct
a radius graph with threshold $6\,\mathrm{cm}$. Each edge $(m,n)$ carries the
relative position $r_{mn}=x_n-x_m$ and its invariant norm $\|r_{mn}\|_2$.
Spherical-harmonic bases computed from $r_{mn}$ couple input and output irreps
in the SE(3)-Transformer convolutions. Because all geometric messages depend
on relative positions, the graph network is translation invariant and
rotation equivariant for a fixed corresponding graph.

\paragraph{SE(3)-Transformer backbone.}
The backbone contains four single-head SE(3)-attention blocks, each followed
by an equivariant normalization layer. Its hidden fiber is
\begin{equation*}
    \mathcal{H}
    =\bigoplus_{\ell=0}^{3}
      \left(\mathbb{R}^{8}\otimes\mathcal{V}_{\ell}\right).
\end{equation*}
A final equivariant convolution projects the hidden fiber to type-0
output channels, one for each object-bound stage. For stage $j$, we write the
selected scalar field as
\begin{equation*}
    \mathbf{s}^{(j)}
    =\mathcal{S}_{\theta}(\mathcal{P},j)
    =\{s_m^{(j)}\}_{m=1}^{N_v},
    \qquad s_m^{(j)}\in\mathcal{V}_0,
\end{equation*}
where $N_v$ is the number of voxelized points. The stage query selects an
output channel but carries no spatial representation. Since the output is
type-0, rotating the input geometry preserves the score attached to each
corresponding point.

\paragraph{Score readout and localization.}
Given the stage-conditioned scalar field $\mathbf{s}^{(j)}$ produced by the
SE(3)-Transformer, we apply a masked softmax over valid nodes to obtain
normalized point weights. At deployment, we deterministically retain the
high-score support and renormalize the corresponding weights as
$\widetilde{\alpha}_m^{(j)}$. The object-centric localization center is then
computed as
$\mathbf{c}^{(j)}=\sum_m\widetilde{\alpha}_m^{(j)}x_m$.
We collect score normalization, support selection, high-resolution cropping,
and centering into the deterministic operator
\begin{equation}
    (\mathcal{P}_{\mathrm{loc}}^{(j)},\mathbf{c}^{(j)})
    =
    \mathcal{C}(\mathcal{P},\mathbf{s}^{(j)}).
    \label{eq:localization_operator}
\end{equation}

\subsection{Hierarchical Equivariant Pose Prediction}
\label{sec:pose_network}

Given $\mathcal{P}_{\mathrm{loc}}^{(j)}$ and stage $j$, the local pose model
$\mathcal{F}_\phi$ predicts the corresponding ordered keypose subsequence. It
uses only the selected geometry. As shown in panel B of
Fig.~\ref{fig:equikey_architecture}, $\mathcal{F}_\phi$ contains a point-level
vector-neuron (VN) encoder, a hierarchical region abstraction, an equivariant
relation encoder, and stage-conditioned pose heads.

\paragraph{Equivariant feature representation.}
The local encoder represents each feature channel as a type-1 vector
$\mathbf{v}_c\in\mathcal{V}_1\simeq\mathbb{R}^3$ and employs Vector Neuron
(VN) layers~\citep{deng2021vector} throughout the network. We denote the space
of $C$ type-1 vector channels by
$\mathcal{W}_C=\mathbb{R}^{C}\otimes\mathcal{V}_1$. A $C$-channel feature is
written as
$\mathbf{V}=[\mathbf{v}_1,\ldots,\mathbf{v}_C]\in\mathbb{R}^{C\times3}$,
with rotations acting jointly on the vector dimension. VN operations preserve
$\mathrm{SO}(3)$ equivariance, while norms and inner products provide
rotation-invariant scalar quantities used by the subsequent relation modules.

\paragraph{Localized and centered object geometry.}

For stage $j$, the localization operator
$\mathcal{C}$ extracts the local point cloud
$\mathcal{P}_{\mathrm{loc}}^{(j)}$ and its geometric reference center
$\mathbf{c}^{(j)}$. The crop is padded or subsampled to
$N_{\mathrm{loc}}=512$ points and represented in centered coordinates
$\bar{x}_m=(x_m-\mathbf{c}^{(j)})/r$, with $r=0.12\,\mathrm{m}$.
A binary validity mask $\mu_m\in\{0,1\}$ excludes padded points from graph
construction and pooling. Localization quality affects which geometry is
observed, but the pose model is conditional only on the resulting crop and
stage index.

\paragraph{Point-level VN encoding and region tokenization.}

We construct a Euclidean $k$-nearest-neighbor graph with $k=8$ on the valid
centered points. For every directed edge $(m,n)$, the input feature is
\begin{equation*}
    \mathbf{e}_{mn}
    =\left[
        \widehat{\bar{x}}_m\times\bar{x}_n,
        \bar{x}_n-\bar{x}_m,
        \bar{x}_m
      \right]\in\mathcal{V}_1^{\oplus3},
\end{equation*}
where $\widehat{\bar{x}}_m=\bar{x}_m/\|\bar{x}_m\|_2$ denotes the
normalized local direction.

A VN layer maps this feature to 128 vector channels and averages messages over
the neighbors. Five subsequent VN blocks combine point-wise features with a
masked global vector summary. Their outputs are concatenated and projected to
$\mathbf{H}\in\mathbb{R}^{N_{\mathrm{loc}}\times C\times3}$ with $C=128$.

To reduce point-level redundancy, we select $G=32$ region centers
$\{\mathbf{c}_g\}_{g=1}^{G}$ by masked farthest-point sampling. Each region
pools the features of its 16 nearest valid points $\mathcal{N}_g$, as expanded
in panel B(a) of Fig.~\ref{fig:equikey_architecture}:
\begin{equation}
    \mathbf{v}^{(0)}_g
    =\phi_{\mathrm{reg}}
      \left(
        \left[
          \frac{1}{|\mathcal{N}_g|}
          \sum_{m\in\mathcal{N}_g}\mathbf{H}_m,
          \mathbf{c}_g
        \right]
      \right),
    \label{eq:region_token}
\end{equation}
where $\phi_{\mathrm{reg}}$ is a
$\operatorname{VN}_{C+1\rightarrow C}$ layer. The resulting region tokens
$\mathsf{V}^{(0)}
=(\mathbf{v}^{(0)}_1,\ldots,\mathbf{v}^{(0)}_G)$ form a feature tensor in
$\mathbb{R}^{G\times C\times3}$.

\paragraph{Hierarchical relation attention.}

We apply three relation blocks to the region tokens. Each block uses invariant
scalars to determine which regions should communicate, while the transmitted
values remain type-1 vectors. Panel B(b) of
Fig.~\ref{fig:equikey_architecture} visualizes this invariant-gated equivariant
message passing. For region $g$, let $\mathbf{v}_{g,c}$ denote its $c$-th
vector channel. Vector norms define the invariant descriptor
\begin{equation*}
    \mathbf{u}_g
    =[\|\mathbf{v}_{g,1}\|_2,\ldots,\|\mathbf{v}_{g,C}\|_2]
    \in\mathbb{R}^{C}.
\end{equation*}
For attention head $h$, shared affine maps produce scalar queries and keys,
\begin{equation*}
    \mathbf{q}_{hg}=\mathbf{W}^{Q}_h\mathbf{u}_g+\mathbf{b}^{Q}_h,
    \qquad
    \mathbf{k}_{hg}=\mathbf{W}^{K}_h\mathbf{u}_g+\mathbf{b}^{K}_h.
\end{equation*}
The inter-region attention logit is
\begin{align*}
    \ell_{hgg'}={}&
    \frac{\mathbf{q}_{hg}^{\top}\mathbf{k}_{hg'}}{\sqrt{d_h}}
    +b_h(\|\mathbf{c}_{g'}-\mathbf{c}_g\|_2^2) 
    +\frac{\gamma_h}{C}
      \sum_{c=1}^{C}\mathbf{v}_{g,c}^{\top}\mathbf{v}_{g',c},
\end{align*}
where $d_h=32$, $b_h(\cdot)$ is a learned distance-bias function, and
$\gamma_h$ is a learned coefficient. Every term is rotation invariant. Hence
$
    A_{hgg'}=\operatorname{softmax}_{g'}(\ell_{hgg'})
$
is a type-0 scalar. 

We average the four attention heads to obtain
$A_{gg'}=\frac{1}{4}\sum_h A_{hgg'}$, forming
$\mathsf{A}\in\mathbb{R}^{G\times G}$. A type-1 value projection
$\psi_V:\mathcal{W}_C\rightarrow\mathcal{W}_C$ is applied independently to
each region, after which $\mathsf{A}$ acts only on the region axis:
\begin{align*}
    \overline{\mathbf{v}}_g
        =\sum_{g'=1}^{G}A_{gg'}\psi_V(\mathbf{v}_{g'}),\qquad
    \overline{\mathbf{r}}_g
        =\sum_{g'=1}^{G}A_{gg'}(\mathbf{c}_{g'}-\mathbf{c}_g).
\end{align*}
The region token is updated by
\begin{equation}
    \mathbf{v}'_g
    =\mathbf{v}_g+\phi_{\mathrm{rel}}
      ([\mathbf{v}_g,\overline{\mathbf{v}}_g,
        \overline{\mathbf{r}}_g]),
    \label{eq:relation_update}
\end{equation}
where $\phi_{\mathrm{rel}}$ is a
$\operatorname{VN}_{2C+1\rightarrow C}$ layer. Invariant attention weights
therefore gate equivariant vector messages without changing their
representation type.

\paragraph{Global equivariant feature and pose decoding.}
For each final token, let
$\mathbf u_g^{(3)}=[\|\mathbf v_{g,1}^{(3)}\|_2,\ldots,
\|\mathbf v_{g,C}^{(3)}\|_2]$. An invariant MLP scores these norm descriptors, and
the resulting softmax weights are used to pool the region features into a
global equivariant descriptor $\mathbf{z}\in\mathcal{W}_C$. We additionally
augment this descriptor with equivariant second- and third-order geometric
moments,
\begin{equation}
    \boldsymbol{\Sigma}
    =
    \frac{1}{N_{\mathrm{valid}}}
    \sum_m\mu_m\bar{x}_m\bar{x}_m^{\top},
    \qquad
    \boldsymbol{\mu}_3
    =
    \frac{1}{N_{\mathrm{valid}}}
    \sum_m\mu_m\|\bar{x}_m\|_2^2\bar{x}_m,
    \label{eq:architecture_geometric_moments}
\end{equation}
where $N_{\mathrm{valid}}=\sum_m\mu_m$. These geometric features are fused as
\begin{equation}
    \widetilde{\mathbf{z}}
    =\phi_{\mathrm{mom}}
      ([\mathbf{z},\boldsymbol{\Sigma}\mathbf{z},
        \boldsymbol{\mu}_3])
    \in\mathcal{W}_C,
    \label{eq:architecture_moment_fusion}
\end{equation}
where $\phi_{\mathrm{mom}}$ denotes an equivariant VN fusion layer.

The resulting descriptor is routed to stage-specific pose heads that predict
a translation offset $\widehat{\boldsymbol{\delta}}_i$ and two type-1 rotation
vectors $\mathbf{u}_i,\mathbf{v}_i$ for each
$i\in\mathcal{I}_j$. The translation offsets are scaled by $0.45$ and added
to the geometric reference center to obtain
$\widehat{\mathbf{t}}_i
=\mathbf{c}^{(j)}+\widehat{\boldsymbol{\delta}}_i$.
The rotation vectors are converted to a right-handed rotation
$\widehat{\mathbf{R}}_i
=\operatorname{IMGS}(\mathbf{u}_i,\mathbf{v}_i)$
using Iterative Modified Gram--Schmidt orthonormalization. Together,
$\widehat{\mathbf{R}}_i$ and $\widehat{\mathbf{t}}_i$ define the predicted
keypose $\widehat{k}_i\in\mathrm{SE}(3)$.

\subsection{Training Objectives and Implementation Details}
\label{sec:equikey_training_details}

\paragraph{Training objectives.}
The score model is supervised by the segmentation-derived soft mask target
$\tilde{w}_m^{(j)}\in[0,1]$ using a foreground--background balanced binary
cross-entropy,
\begin{equation*}
    \mathcal{L}_{\mathrm{score}}^{(j)}
    =\operatorname{BCE}_{\mathrm{bal}}
      \left(\{s_m^{(j)}\}_m,
             \{\tilde{w}_m^{(j)}\}_m\right),
    \label{eq:score_training_loss}
\end{equation*}
where the two soft-label contributions are normalized separately so that the
background does not dominate. This target is used only for training
$\mathcal S_\theta$ and is absent at inference.

For direct pose regression, let
$\mathbf{T}_i^*=(\mathbf{R}_i^*,\mathbf{t}_i^*)$ and
$K_j=|\mathcal I_j|$. We use
\begin{align*}
    \mathcal{L}_{\mathrm{pos}}^{(j)}
      &=\frac{1}{K_j}\sum_{i\in\mathcal I_j}
        \|\widehat{\mathbf t}_i-\mathbf t_i^*\|_2,\\
    \mathcal{L}_{\mathrm{mat}}^{(j)}
      &=\frac{1}{9K_j}\sum_{i\in\mathcal I_j}
        \|\widehat{\mathbf R}_i-\mathbf R_i^*\|_F^2,\\
    \mathcal{L}_{\mathrm{geo}}^{(j)}
      &=\frac{1}{K_j}\sum_{i\in\mathcal I_j}
        d_{\mathrm{SO}(3)}
        (\widehat{\mathbf R}_i,\mathbf R_i^*),\\
    \mathcal{L}_{\mathrm{offset}}^{(j)}
      &=\frac{1}{K_j}\sum_{i\in\mathcal I_j}
        \|\widehat{\boldsymbol\delta}_i
          -(\mathbf t_i^*-\mathbf c^{(j)})\|_2.
    \label{eq:direct_pose_terms}
\end{align*}
Here $d_{\mathrm{SO}(3)}$ is the standard rotation geodesic distance. For the
set $\mathcal C_j$ of consecutive valid index pairs, we also supervise the
relative transforms:
\begin{equation*}
\begin{aligned}
    \mathcal{L}_{\mathrm{relative}}^{(j)}
    ={}&\frac{1}{|\mathcal C_j|}\sum_{(i,i^+)\in\mathcal C_j}
      \Big[
      \|\operatorname{trans}(\widehat{\mathbf T}_i^{-1}
          \widehat{\mathbf T}_{i^+})
       -\operatorname{trans}((\mathbf T_i^*)^{-1}
          \mathbf T_{i^+}^*)\|_2\\
      &\quad+d_{\mathrm{SO}(3)}\!\big(
        \operatorname{rot}(\widehat{\mathbf T}_i^{-1}
          \widehat{\mathbf T}_{i^+}),
        \operatorname{rot}((\mathbf T_i^*)^{-1}
          \mathbf T_{i^+}^*)\big)
      \Big],
\end{aligned}
    \label{eq:relative_pose_loss}
\end{equation*}
with this term set to zero when $|\mathcal C_j|=0$. The complete pose objective
is
\begin{equation*}
    \mathcal{L}_{\mathrm{pose}}^{(j)}
    =\lambda_p\mathcal{L}_{\mathrm{pos}}^{(j)}
     +\lambda_m\mathcal{L}_{\mathrm{mat}}^{(j)}
     +\lambda_g\mathcal{L}_{\mathrm{geo}}^{(j)}
     +\lambda_o\mathcal{L}_{\mathrm{offset}}^{(j)}
     +\lambda_r\mathcal{L}_{\mathrm{relative}}^{(j)},
\end{equation*}
where $(\lambda_p,\lambda_m,\lambda_g,\lambda_o,\lambda_r)
=(1.0,0.2,0.2,1.0,0.1)$; losses are averaged over stages in the batch.

\paragraph{Implementation details.}
The pose network uses 128 vector channels, five point-level VN blocks, 32
regions, 16 points per region, three relation blocks, four attention heads,
and two-layer rotation heads with 256 hidden vector channels. The pose network
operates on geometry only; RGB is used solely by the upstream localization
module when required. Depending on the number of keypose slots and
stage-specific readout heads, the complete model contains approximately
1.21--2.13M parameters across our task configurations. Unless otherwise stated, both
stages are optimized with AdamW using a batch size of 1, a constant learning
rate of $10^{-4}$, and weight decay $10^{-2}$; gradients are clipped to a
maximum norm of 10. We
train the score model for 5,000 epochs and the pose model for 10,000 epochs,
freezing $\mathcal{S}_\theta$ throughout pose training. On a single NVIDIA
GeForce RTX 4070 with 12 GB of memory, the score and pose stages take
approximately 57 minutes and 20--40 minutes, respectively, for our
one-demonstration task configurations, corresponding to roughly 1.3--1.6
hours per task in total. Pose-stage augmentation includes random yaw
rotations, stage-dependent crop-center jitter, point dropout, partial
occlusion, local patch removal, and clipped Gaussian coordinate noise.

\section{Equivariance Analysis}
\label{sec:equivariance_analysis}
\label{app:se3_equivariance}

We analyze equivariant localization, rotation-equivariant prediction on a
centered crop, and assembly of the predicted keyposes in the global frame.
The operator identities below hold under the stated correspondence assumptions.

\subsection{Preliminaries and Group Action}
\label{sec:equivariance_preliminaries}

Let $\mathbf G=(\mathbf Q,\mathbf b)\in\mathrm{SE}(3)$, where
$\mathbf Q\in\mathrm{SO}(3)$, act on a colored point cloud by
\begin{equation}
    \mathbf G\cdot\mathcal P
    =\{(\mathbf Q x_m+\mathbf b,f_m)\}_{m=1}^{N}.
    \label{eq:point_cloud_group_action}
\end{equation}
This is an active transformation of an already reconstructed cloud:
appearance features are transported with their points and carry the trivial
representation. It is not a new physical camera observation, which can
change visibility and appearance. We use $\pi_{\mathbf G}$ for the
correspondence of indices at each stage of the discrete pipeline.

A type-$\ell$ feature transforms by $D^{(\ell)}(\mathbf Q)$; type-0
scalars are invariant and type-1 vectors transform by
$\mathbf v\mapsto\mathbf Q\mathbf v$. For $C$ vector channels write
$\rho_C(\mathbf Q)=\mathbf I_C\otimes\mathbf Q$. Indexed equivariance means
\begin{equation}
    \mathbf y'_{\pi_{\mathbf G}(m)}
    =D^{(\ell)}(\mathbf Q)\mathbf y_m.
    \label{eq:indexed_feature_equivariance}
\end{equation}
Equivariant maps compose. Invariant scalars may gate equivariant values:
if $A'_{\pi(i)\pi(k)}=A_{ik}$ and
$\mathbf y'_{\pi(k)}=\rho(\mathbf Q)\mathbf y_k$, then
\begin{equation}
    \sum_k A'_{\pi(i)\pi(k)}\mathbf y'_{\pi(k)}
    =\rho(\mathbf Q)\sum_k A_{ik}\mathbf y_k.
    \label{eq:invariant_gated_aggregation}
\end{equation}
We assume correspondence-preserving discrete selections throughout:
score-based selections have unique outcomes; KNN and farthest-point
sampling (FPS) use invariant distances; and the FPS seed and tie breaking
preserve point correspondence. Exact ties can instead be excluded.

\subsection{Equivariant Score Field and Localization}
\label{sec:score_field_equivariance}

The score at each corresponding voxel node is a type-0 scalar. The
spatial score field still moves with its supporting nodes. We use the
score vector $\mathbf s^{(j)}=\mathcal S_\theta(\mathcal P,j)$ defined
in Sec.~\ref{sec:score_field}; $\pi_{\mathbf G}$ permutes its entries
according to voxel-node correspondence.

\paragraph{Proposition 1 (score field and localization).}
Assume that voxelization and radius-graph construction preserve node and
edge correspondence under $\mathbf G$, and that support selection and
radius cropping preserve correspondence. Then
\begin{equation}
    \mathcal S_\theta(\mathbf G\cdot\mathcal P,j)
    =\pi_{\mathbf G}\mathcal S_\theta(\mathcal P,j),
    \qquad
    s_{\pi_{\mathbf G}(m)}^{(j)\prime}=s_m^{(j)},
    \label{eq:score_scalar_equivariance}
\end{equation}
The associated voxel-node coordinates transform by
$x_{\pi_{\mathbf G}(m)}^{\mathrm v\prime}
=\mathbf Qx_m^{\mathrm v}+\mathbf b$, so the scores move with their
spatial support. If localization
$\mathcal C(\mathcal P,\mathbf s^{(j)})$ returns a centered crop
$\mathcal P_{\mathrm{loc}}^{(j)}$ and
center $\mathbf c^{(j)}$, then
\begin{equation}
    \mathcal C(\mathbf G\cdot\mathcal P,
                \pi_{\mathbf G}\mathbf s^{(j)})
    =\bigl(\mathbf Q\cdot\mathcal P_{\mathrm{loc}}^{(j)},
            \mathbf Q\mathbf c^{(j)}+\mathbf b\bigr).
    \label{eq:score_crop_equivariance}
\end{equation}
Here $\mathbf Q$ rotates centered coordinates and transports their
associated appearance features.

\paragraph{Proof.}
On corresponding graph edges,
$r'_{\pi(m)\pi(n)}=\mathbf Qr_{mn}$ and
$\|r'_{\pi(m)\pi(n)}\|_2=\|r_{mn}\|_2$.
The spherical-harmonic bases and SE(3)-Transformer
layers~\citep{fuchs2020se} therefore carry their assigned irreps
through the backbone. Its final type-0 channel gives identical scores
at corresponding nodes.
Masked softmax preserves the scores' correspondence, and deterministic
support selection preserves it by assumption. Thus
$\widetilde\alpha_{\pi_{\mathbf G}(m)}^{(j)\prime}
=\widetilde\alpha_m^{(j)}$, with both sets of weights summing to one.
Using the corresponding voxel-node coordinates, we obtain
\begin{equation}
    \mathbf c^{(j)\prime}
    =\sum_m\widetilde\alpha_m^{(j)}
      (\mathbf Qx_m^{\mathrm v}+\mathbf b)
    =\mathbf Q\mathbf c^{(j)}+\mathbf b.
    \label{eq:localization_center_transform}
\end{equation}
Rigid motions preserve distances to this center and thus the corresponding
radius crop of the original high-resolution cloud. For every selected
point $x_m$, its centered coordinates transform as
$(\mathbf Qx_m+\mathbf b)
 -(\mathbf Q\mathbf c^{(j)}+\mathbf b)
 =\mathbf Q(x_m-\mathbf c^{(j)})$.
This establishes Eq.~\eqref{eq:score_crop_equivariance}.\hfill$\square$

\subsection{Rotational Equivariance of the Local Pose Model}
\label{sec:crop_keypose_equivariance}

Centering removes translation from the input action. For a fixed scalar
radius $r>0$, define
$\bar x_m=(x_m-\mathbf c^{(j)})/r$. Proposition 1 yields
$\bar x'_{\pi_{\mathbf G}(m)}=\mathbf Q\bar x_m$; the local model therefore
needs only SO(3) equivariance.

\paragraph{Lemma 1 (point and region features).}
Assume corresponding crop points, correspondence-preserving KNN and FPS,
and distance-based region assignments. Suppose the vector-linear and VN
layers preserve type-1 representations. Relabeling corresponding regions
by the same $g$ gives
\begin{equation}
    \mathbf H'_m=\rho_C(\mathbf Q)\mathbf H_m,\quad
    \mathbf c'_g=\mathbf Q\mathbf c_g,\quad
    \mathbf v_g^{(0)\prime}
       =\rho_C(\mathbf Q)\mathbf v_g^{(0)}.
    \label{eq:region_token_equivariance}
\end{equation}
\emph{Proof.}
Distances preserve KNN and the FPS sequence under the stated seed and tie
conditions. For nonzero $\bar x_m$, normalization satisfies
$\widehat{\mathbf Q\bar x_m}=\mathbf Q\widehat{\bar x}_m$;
any zero-vector convention must obey the same law.
Also $(\mathbf Q a)\times(\mathbf Q b)=\mathbf Q(a\times b)$ for
$\mathbf Q\in\mathrm{SO}(3)$. Thus all three vector channels of the
edge input in Sec.~\ref{sec:pose_network} rotate by $\mathbf Q$.
The VN layers and masked neighbor/global pooling then yield the stated
law for $\mathbf H_m$. FPS centers and their nearest-point sets correspond,
so $\mathbf c'_g=\mathbf Q\mathbf c_g$ and the pooled vector in
Eq.~\eqref{eq:region_token} transforms by $\rho_C(\mathbf Q)$.
Applying the equivariant $\phi_{\mathrm{reg}}$ proves the token
identity in Eq.~\eqref{eq:region_token_equivariance}.\hfill$\square$

\paragraph{Lemma 2 (relation blocks).}
If attention logits use only invariant scalars, channel norms, distances,
and inner products, while value and update maps are type-1 equivariant,
then attention weights are invariant and output region tokens remain
equivariant.

\emph{Proof.}
By Lemma 1, the channel norms satisfy $\mathbf u'_g=\mathbf u_g$,
and the scalar queries and keys in Sec.~\ref{sec:pose_network} are unchanged.
Pairwise squared distances and the channel-wise dot products are also
invariant. All three terms of the attention logit therefore satisfy
$\ell'_{hgg'}=\ell_{hgg'}$, so both the head-wise softmax and the
head average give $A'_{gg'}=A_{gg'}$. These weights gate equivariant
values and relative positions:
\begin{align*}
    \overline{\mathbf v}'_g
      &=\sum_{g'} A_{gg'}\psi_V(\rho_C(\mathbf Q)\mathbf v_{g'})
       =\rho_C(\mathbf Q)\overline{\mathbf v}_g,\\
    \overline{\mathbf r}'_g
      &=\sum_{g'} A_{gg'}\mathbf Q(\mathbf c_{g'}-\mathbf c_g)
       =\mathbf Q\overline{\mathbf r}_g.
\end{align*}
The inputs to $\phi_{\mathrm{rel}}$ in
Eq.~\eqref{eq:relation_update} consequently carry $2C+1$ type-1
channels. Its output and the residual both transform by
$\rho_C(\mathbf Q)$, giving
$(\mathbf v_g^{+})'=\rho_C(\mathbf Q)\mathbf v_g^{+}$.
Applying the same argument to each of the three blocks proves the
claim.\hfill$\square$

\paragraph{Lemma 3 (pose decoding).}
Let invariant pooling weights aggregate the final region tokens into
$\mathbf z$. Use the validity mask $\mu_m$, moments
$(\boldsymbol\Sigma,\boldsymbol\mu_3)$, and fusion map of
Eqs.~\eqref{eq:architecture_geometric_moments} and
\eqref{eq:architecture_moment_fusion}. Suppose the stage-conditioned
offset and frame heads consist of equivariant vector operations. Then,
for every keypose $i\in\mathcal I_j$,
\begin{equation}
    \widehat{\boldsymbol\delta}'_i
      =\mathbf Q\widehat{\boldsymbol\delta}_i,\quad
    \mathbf u'_i=\mathbf Q\mathbf u_i,\quad
    \mathbf v'_i=\mathbf Q\mathbf v_i.
    \label{eq:pose_readout_equivariance}
\end{equation}
\emph{Proof.}
Invariant pooling and Lemma 2 give
$\mathbf z'=\rho_C(\mathbf Q)\mathbf z$. Corresponding masks and
$N_{\mathrm{valid}}$ are unchanged, while
$\bar x_m'=\mathbf Q\bar x_m$ and $\|\bar x_m'\|=\|\bar x_m\|$.
Substitution into Eq.~\eqref{eq:architecture_geometric_moments} gives
\begin{equation*}
    \boldsymbol\Sigma'=\mathbf Q\boldsymbol\Sigma\mathbf Q^\top,
    \qquad
    \boldsymbol\mu_3'=\mathbf Q\boldsymbol\mu_3.
\end{equation*}
For each channel $\mathbf z_c$, therefore,
$\boldsymbol\Sigma'(\mathbf Q\mathbf z_c)
=\mathbf Q(\boldsymbol\Sigma\mathbf z_c)$.
All inputs to $\phi_{\mathrm{mom}}$ are thus type-1 vectors; its
VN fusion and the stage-conditioned vector heads preserve this law.
The scalar factor $0.45$ in the offset head also commutes with
$\mathbf Q$, and the stage index $j$ is unchanged, yielding
Eq.~\eqref{eq:pose_readout_equivariance}.\hfill$\square$

\paragraph{Proposition 2 (local pose equivariance).}
Under Lemmas 1--3,
\begin{equation}
    \mathcal F_\phi(\mathbf Q\cdot\mathcal P_{\mathrm{loc}}^{(j)},j)
    =\mathbf Q\cdot\mathcal F_\phi(\mathcal P_{\mathrm{loc}}^{(j)},j),
    \label{eq:local_pose_equivariance}
\end{equation}
where $\mathbf Q$ acts on each output vector
$(\widehat{\boldsymbol\delta}_i,\mathbf u_i,\mathbf v_i)$.

\emph{Proof.}
The lemmas establish equivariance of the region construction, relation
reasoning, and every stage-conditioned readout; composition completes the
proof.\hfill$\square$

\subsection{End-to-End SE(3) Equivariance}
\label{sec:end_to_end_se3_equivariance}

The localization center $\mathbf c^{(j)}$ both centers the crop and
restores the predicted local offset to the global frame:
\begin{equation}
    \widehat{\mathbf t}_i
      =\mathbf c^{(j)}+\widehat{\boldsymbol\delta}_i.
    \label{eq:center_translation_restoration}
\end{equation}
Its transformation law follows from Proposition 1. Let
$\widehat{\mathbf R}_i=\operatorname{IMGS}(\mathbf u_i,\mathbf v_i)$
denote the rotation readout used by the model.
For the end-to-end result, assume that this readout is well-defined on
the predicted vectors and obeys
\begin{equation}
    \operatorname{IMGS}(\mathbf Q\mathbf u,\mathbf Q\mathbf v)
      =\mathbf Q\operatorname{IMGS}(\mathbf u,\mathbf v)
    \quad\text{for all }\mathbf Q\in\mathrm{SO}(3).
    \label{eq:imgs_rotation_equivariance}
\end{equation}
Any degeneracy handling in the IMGS implementation must preserve
this identity. In particular, projection by invariant dot products,
normalization, and cross products commute with proper rotations; an
iteration built only from these operations inherits the identity.
The exact IMGS iteration and its fallback behavior are not specified
above, so we keep Eq.~\eqref{eq:imgs_rotation_equivariance} as an
explicit condition.

\paragraph{Corollary 1 (end-to-end equivariance).}
Under Propositions 1 and 2 and
Eq.~\eqref{eq:imgs_rotation_equivariance}, the stage-level predictor
$\mathcal E_{\theta,\phi}$ satisfies
\begin{equation}
    \mathcal E_{\theta,\phi}(\mathbf G\cdot\mathcal P,j)
    =\mathbf G\cdot\mathcal E_{\theta,\phi}(\mathcal P,j),\qquad
    \mathbf G\cdot(\widehat{\mathbf T}_i)_{i\in\mathcal I_j}
      =(\mathbf G\widehat{\mathbf T}_i)_{i\in\mathcal I_j}.
    \label{eq:se3_equivariance_main}
\end{equation}
Predicted poses are expressed in the input cloud's global frame, so
$\mathrm{SE}(3)$ acts on their homogeneous transforms by left
multiplication. Here $\widehat{\mathbf T}_i$ is the homogeneous-matrix
form of the keypose $\widehat k_i$ defined in Sec.~\ref{sec:pose_network}.

\paragraph{Proof.}
By Eq.~\eqref{eq:imgs_rotation_equivariance},
$\widehat{\mathbf R}'_i
=\operatorname{IMGS}(\mathbf Q\mathbf u_i,\mathbf Q\mathbf v_i)
=\mathbf Q\widehat{\mathbf R}_i$.
For the translation,
\begin{equation*}
    \widehat{\mathbf t}'_i
    =(\mathbf Q\mathbf c^{(j)}+\mathbf b)
      +\mathbf Q\widehat{\boldsymbol\delta}_i
    =\mathbf Q\widehat{\mathbf t}_i+\mathbf b.
\end{equation*}
Thus
\begin{equation}
    \widehat{\mathbf T}'_i
     =\begin{bmatrix}
         \mathbf Q\widehat{\mathbf R}_i &
         \mathbf Q\widehat{\mathbf t}_i+\mathbf b\\
         \mathbf 0^\top & 1
       \end{bmatrix}
     =\mathbf G\widehat{\mathbf T}_i
\end{equation}
for every index in the ordered subsequence.\hfill$\square$

\paragraph{Equivariance in practice.}
The preceding analysis establishes the SE(3) transformation law for EquiKey when a reconstructed point cloud and its induced neighborhoods, crops, and regions maintain their correspondences. In practice, voxelization and point sampling may perturb these correspondences, while a change in camera viewpoint may alter visibility and depth. The analysis identifies the geometric structure preserved by the model under these well-defined conditions, with practical deviations arising during input construction. This design remains effective in our settings: EquiKey generalizes to unseen spatial configurations from a single demonstration, as shown in our experiments.

\section{EquiKey-VLA Architecture}
\label{app:architecture}

\begin{table}[!ht]
\centering
\caption{\textbf{\equikeyvla Architecture Specifications.} Rows marked with ($\star$) highlight our proposed \SEthree-equivariant keypose conditioning mechanisms.}
\label{tab:architecture_details}
\small
\setlength{\tabcolsep}{3.5pt}
\renewcommand{\arraystretch}{1.15}

\resizebox{\linewidth}{!}{
\begin{tabular}{llcll}
\toprule
\textbf{Module} & \textbf{Layer Type} & \textbf{Layer Num} & \textbf{Input Shape} & \textbf{Output Shape} \\
\midrule
\multicolumn{5}{c}{\textbf{SigLIP Vision Tower (per view, $V=3$)}} \\
\midrule
SiglipVisionTransformer & SiglipVisionEmbeddings & 1 & $(B, 3, 224, 224)$ & $(B, 256, 1152)$ \\
& SiglipEncoderLayer & 27 & $(B, 256, 1152)$ & $(B, 256, 1152)$ \\
& LayerNorm & 1 & $(B, 256, 1152)$ & $(B, 256, 1152)$ \\
\midrule
\multicolumn{5}{c}{\textbf{PaliGemma Multi-Modal Projector (per view)}} \\
\midrule
Vision Projector & Linear & 1 & $(B, 256, 1152)$ & $(B, 256, 2048)$ \\
\midrule
\multicolumn{5}{c}{\textbf{Understanding Expert (Gemma-2B)}} \\
\midrule
Text Embedding ($\star$) & Embedding & 1 & $(B, 320)$ & $(B, 320, 2048)$ \\
Language Transformer ($\star$) & GemmaDecoderLayer & 18 & $(B, 1088, 2048)$ & $(B, 1088, 2048)$ \\
Norm & RMSNorm & 1 & $(B, 1088, 2048)$ & $(B, 1088, 2048)$ \\
\midrule
\multicolumn{5}{c}{\textbf{Action Expert (Gemma-300M)}} \\
\midrule
Expert Transformer ($\star$) & GemmaDecoderLayer & 18 & $(B, 30, 1024)$ & $(B, 30, 1024)$ \\
Norm & AdaRMSNorm & 1 & $(B, 30, 1024)$ & $(B, 30, 1024)$ \\
Action Output Projection & Linear & 1 & $(B, 30, 1024)$ & $(B, 30, 32)$ \\
\midrule
\multicolumn{5}{c}{\textbf{Projection / Time Embedding}} \\
\midrule
Time Embedding & Sin/Cos & 1 & $(B)$ & $(B, 1024)$ \\
Keypose Projection $E_k$ ($\star$) & Linear + GeLU + Linear(zero-init) & 1 & $(B, 32)$ & $(B, 1024)$ \\
Action In Projection & Linear & 1 & $(B, 30, 32)$ & $(B, 30, 1024)$ \\
\bottomrule
\end{tabular}%
}
\end{table}

\equikeyvla builds on the $\pi_{0.5}$ Mixture-of-Transformers (MoT)
backbone~\citep{black2025pi_}. We investigate keypose conditioning through
the Understanding Expert, the Action Expert, and both via dual-stream
conditioning. Our primary configuration conditions only the Understanding
Expert, as selected by the ablation study. The 20-dimensional robot state,
action, and keypose representations are zero-padded to match the
32-dimensional interface of the pretrained \pio.

\paragraph{Understanding Expert Conditioning.}
The VLM extracts spatial-semantic features from
visual and textual inputs. Three camera views
($V=3$) are processed via a SigLIP-So400M vision tower (27
SiglipEncoderLayers with hidden dimension 1152), producing
$768$ visual tokens, which are subsequently mapped to a
2048-dimensional feature space via a linear Vision Projector. For textual
input, in addition to task instructions $\ell_\tau$ and current robot state
$s_t$, we inject the normalized keypose $k_t \in \mathbb{R}^{32}$. Each
dimension of $k_t$ is normalized using q01/q99 quantile statistics and
discretized into 256 uniform bins. The serialized keypose tokens are appended
directly to the text prompt template:
\begin{center}
\texttt{"Task:\{\text{$\ell_\tau$}\}, State:\{\text{$s_t$}\}, Keypose:\{\text{$k_t$}\}; Action:"}
\end{center}
The resulting text prompt sequence (padded to $320$ tokens) is embedded into a
2048-dimensional representation via the shared Text Embedding layer and
concatenated with the 768 visual tokens, yielding a total sequence length of
$1088$ tokens for the 18-layer Gemma-2B decoder.

\paragraph{Action Expert AdaRMSNorm Modulation.}
The Action Expert generates continuous action trajectories
$a_{t:t+H} \in \mathbb{R}^{30 \times 32}$ ($H=30$) via flow matching.
To inject continuous geometric guidance, the normalized keypose
$\bar{k}_t$ is projected into a 1024-dimensional conditioning vector via a
two-layer MLP $E_k$. The validity-masked keypose embedding
$m_t^k E_k(\bar{k}_t)$ is added directly to the sinusoidal flow-step time
embedding $e_\lambda \in \mathbb{R}^{1024}$ to form the unified conditioning
vector $\tilde{e}_{\lambda,t} \in \mathbb{R}^{1024}$. This vector modulates the
AdaRMSNorm layers across the 18 GemmaDecoderLayers,
steering the denoising trajectory according to the geometric keypose
condition. In the dual-stream variant, both the textual keypose conditioning
in the Understanding Expert and the AdaRMSNorm modulation in the Action Expert
are enabled simultaneously.

\clearpage
\section{RoboTwin 2.0 Simulation Details}
\label{app:task_split}

\begin{center}
    \includegraphics[width=\linewidth]{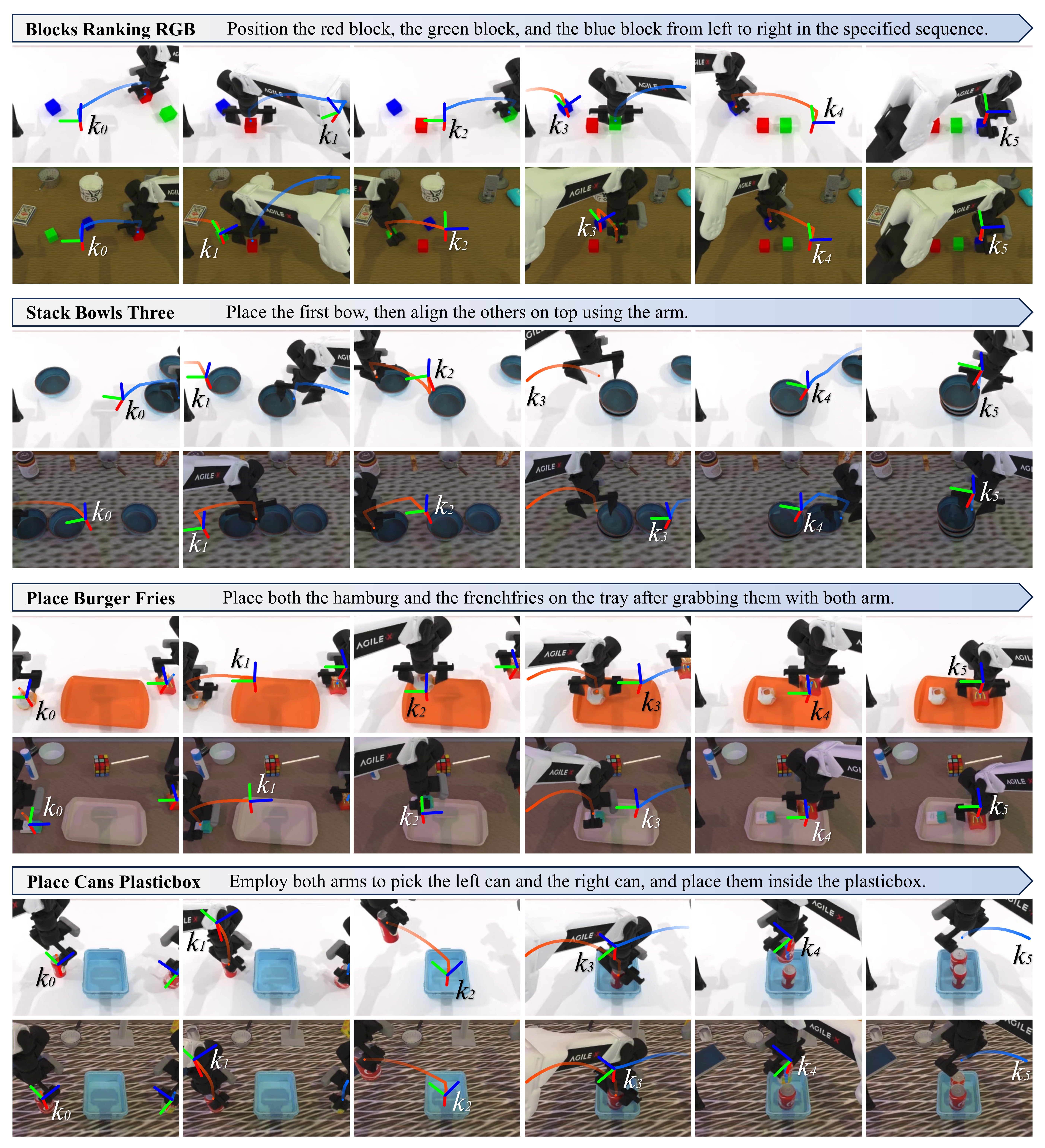}
    \captionof{figure}{
    \textbf{Some RoboTwin 2.0 tasks and predicted keypose sequences.}
    The top and bottom rows show the clean and randomized settings,
    respectively, with colored coordinate frames denoting the nearest future
    SE(3) keypose used for current guidance.}
    \label{fig:robotwin_tasks}
\end{center}

\paragraph{Task Split.}
Following~\citet{li2026causal},
we categorize the 50 tasks according to their manipulation horizons,
including 30 tasks with $H=1$, 15 tasks with $H=2$, and 5 tasks with $H=3$.
We randomly select 10 tasks as the task out-of-distribution (OOD) split while
approximately preserving the overall horizon distribution, and use the
remaining 40 tasks as the in-distribution (ID) split. Some $H=3$ RoboTwin tasks and their predicted keypose sequences are visualized in Fig.~\ref{fig:robotwin_tasks}. Since the randomized setting contains cluttered objects and random backgrounds,
we use SAM3 for one-time object-centric segmentation before \equikey
prediction to improve robustness.

\paragraph{VLA Pretraining Details.}
\rev{We initialize \equikeyvla from the \pio
checkpoint and jointly fine-tune the VLM backbone
and action expert on the 40 ID tasks to incorporate
keypose conditioning.
The resulting shared \equikeyvla is frozen during subsequent
one-shot adaptation, where only the task-specific \equikey
predictor is trained using a single demonstration.
None of the 10 OOD-task demonstrations are used to train
the shared \equikeyvla.}
For $\pi_0$ and \pio, we use the mixed training set described in the main text.
Unless otherwise stated, these models use the same training configuration.
All models are trained using JAX with fully sharded data parallel (FSDP)
training across 8 GPUs, each with 80\,GB of memory. We use AdamW with
$\beta_1=0.9$ and $\beta_2=0.95$, a learning rate of $5\times10^{-5}$, and
a warm-up of 100 optimization steps. Each GPU uses a batch size of 32,
resulting in a global batch size of 256. We clip the gradient norm to 1.0
and maintain an exponential moving average (EMA) of the model parameters
with a decay rate of 0.99. These models are trained for 40,001 optimization
steps. For X-VLA, we use its official default training configuration with AdamW
($\beta_1=0.9$, $\beta_2=0.95$) and a learning rate of $1\times10^{-4}$.
The learning rate is warmed up for 2,000 steps, while the VLM and Transformer
core are frozen for the first 1,000 steps. Training is performed on the same
8-GPU setup with a batch size of 16 per GPU and gradient accumulation over
2 steps, resulting in an effective global batch size of 256. We clip the
gradient norm to 1.0 and train X-VLA for 40,000 optimization steps.

\paragraph{One-Shot Adaptation Baselines.}
Following~\cite{li2026vla}, we adapt the pretrained \pio checkpoint with three parameter-efficient baselines.
\textbf{LoRA} follows the official \pio recipe, inserting low-rank adapters into the attention and MLP projections of both Gemma experts ($r{=}16$ for the 2B VLM and $r{=}32$ for the 300M action expert), while keeping the SigLIP encoder and action/time projection layers trainable, resulting in 467M trainable parameters.
\textbf{FLA} adapts only the visual encoder by inserting rank-16 LoRA adapters into the MLP layers of all 27 SigLIP blocks, resulting in 4.7M trainable parameters.
\textbf{FTM} freezes the entire VLA and learns only a channel-wise affine modulation,
$\hat{F}=(1+\gamma)\odot F+\beta$,
on the SigLIP output tokens, with 4k trainable parameters.
All adapters are initialized to preserve the pretrained model at the start of adaptation.

All three baselines share the same training configuration.
For each OOD task, the adaptor is trained independently using a single
randomly sampled demonstration from that task.
Training is performed in JAX on a single 80\,GB GPU with a batch size of 16.
We use AdamW with $\beta_1=0.9$, $\beta_2=0.95$, weight decay $10^{-10}$,
and gradient-norm clipping at 1.0.
The learning rate is linearly warmed up for 100 steps and then decayed using
a cosine schedule, with a peak learning rate of $2.5\times10^{-5}$ for
LoRA and FLA and $1\times10^{-3}$ for FTM.
Frozen parameters are stored in bfloat16 and no EMA is used, following the
official \pio LoRA setting.
Each task-specific adaptor is trained for 1,000 optimization steps, and we
evaluate the final checkpoint. Detailed training configurations of \equikey
are provided in Appendix~\ref{sec:equikey_training_details}.

\paragraph{Detailed Per-Task Results.}
We provide detailed per-task results for all simulation experiments.
Table~\ref{tab:oneshot_per_task_results} compares task-specific one-shot
adaptation methods, while Table~\ref{tab:ood_per_task_results} reports the
results of general VLA baselines on the 10 OOD tasks.
Tables~\ref{tab:ablation_per_task_results} and
\ref{tab:scheduling_control_per_task_results} provide the corresponding
per-task results for the keypose-conditioning and scheduling/control
ablations, respectively.
For each OOD task, we evaluate both the Easy setting without perturbations
to lighting, background, or table height and the Hard setting with stronger
variations in these factors. For completeness, per-task results on the 40 ID tasks are reported in Table~\ref{tab:id_baseline_per_task_results}.

\begin{table*}[t]
\centering

\caption{
\textbf{Per-task comparison with one-shot adaptation baselines on RoboTwin 2.0.}
We report success rates (\%) for the 10 OOD tasks under the Easy and Hard settings.
}
\label{tab:oneshot_per_task_results}

\begingroup
\fontsize{8pt}{9.5pt}\selectfont
\setlength{\tabcolsep}{4.5pt}
\renewcommand{\arraystretch}{0.95}

\begin{tabular}{@{}lccccccccc@{}}
\toprule
\multirow{2}{*}{\textbf{Simulation Task}}
& \multirow{2}{*}{\textbf{Horizon}}
& \multicolumn{2}{c}{$\pi_{0.5}$ + FLA}
& \multicolumn{2}{c}{$\pi_{0.5}$ + FTM}
& \multicolumn{2}{c}{$\pi_{0.5}$ + LoRA}
& \multicolumn{2}{c}{\textbf{EquiKey-VLA}} \\
\cmidrule(lr){3-4}
\cmidrule(lr){5-6}
\cmidrule(lr){7-8}
\cmidrule(lr){9-10}

& & Easy & Hard
& Easy & Hard
& Easy & Hard
& Easy & Hard \\
\midrule

\textit{Adjust Bottle} & 1
& 42\% & 36\%
& 46\% & 34\%
& 43\% & 31\%
& \textbf{98\%} & \textbf{74\%} \\

\textit{Blocks Ranking Size} & 3
& 24\% & 21\%
& 29\% & 27\%
& 37\% & 24\%
& \textbf{50\%} & \textbf{46\%} \\

\textit{Click Bell} & 1
& \textbf{100\%} & 91\%
& \textbf{100\%} & \textbf{100\%}
& 95\% & \textbf{100\%}
& \textbf{100\%} & 92\% \\

\textit{Move Stapler Pad} & 1
& 0\% & 9\%
& 5\% & 13\%
& 12\% & 6\%
& \textbf{62\%} & \textbf{57\%} \\

\textit{Pick Dual Bottles} & 2
& 77\% & 84\%
& \textbf{92\%} & 62\%
& 88\% & 87\%
& 86\% & \textbf{97\%} \\

\textit{Place A2B Right} & 1
& 9\% & 42\%
& 34\% & 44\%
& 34\% & 28\%
& \textbf{81\%} & \textbf{85\%} \\

\textit{Place Bread Basket} & 1
& 14\% & 35\%
& 27\% & 21\%
& 31\% & 29\%
& \textbf{71\%} & \textbf{62\%} \\

\textit{Place Bread Skillet} & 2
& 0\% & 0\%
& 0\% & 5\%
& 36\% & 5\%
& \textbf{63\%} & \textbf{64\%} \\

\textit{Place Cans Plasticbox} & 2
& 0\% & 0\%
& 0\% & 6\%
& 30\% & 23\%
& \textbf{61\%} & \textbf{95\%} \\

\textit{Shake Bottle Horizontally} & 1
& \textbf{100\%} & \textbf{100\%}
& 99\% & 95\%
& \textbf{100\%} & \textbf{100\%}
& 99\% & 97\% \\

\midrule

\textbf{Average OOD Tasks (\%)} & --
& 36.60 & 41.80
& 43.20 & 40.70
& 50.60 & 43.30
& \textbf{77.10} & \textbf{76.90} \\

\bottomrule
\end{tabular}
\endgroup

\end{table*}

\clearpage

\begin{table*}[p]
\centering

\caption{
\textbf{Per-task comparison with general VLA baselines on RoboTwin 2.0.} We report success rates (\%) for the 10 OOD tasks under the Easy and Hard settings.
}
\label{tab:ood_per_task_results}

\begingroup
\fontsize{8pt}{9.5pt}\selectfont
\setlength{\tabcolsep}{4.5pt}
\renewcommand{\arraystretch}{0.95}

\begin{tabular}{@{}lccccccccc@{}}
\toprule
\multirow{2}{*}{\textbf{Simulation Task}}
& \multirow{2}{*}{\textbf{Horizon}}
& \multicolumn{2}{c}{$\pi_0$}
& \multicolumn{2}{c}{$\pi_{0.5}$}
& \multicolumn{2}{c}{X-VLA}
& \multicolumn{2}{c}{\textbf{EquiKey-VLA}} \\
\cmidrule(lr){3-4}
\cmidrule(lr){5-6}
\cmidrule(lr){7-8}
\cmidrule(lr){9-10}

& & Easy & Hard
& Easy & Hard
& Easy & Hard
& Easy & Hard \\
\midrule

\textit{Adjust Bottle} & 1
& 8\% & 2\%
& 14\% & 13\%
& 7\% & 1\%
& \textbf{98\%} & \textbf{74\%} \\

\textit{Blocks Ranking Size} & 3
& 26\% & 16\%
& 11\% & 9\%
& 23\% & 24\%
& \textbf{50\%} & \textbf{46\%} \\

\textit{Click Bell} & 1
& 97\% & 95\%
& 89\% & \textbf{96\%}
& 90\% & 89\%
& \textbf{100\%} & 92\% \\

\textit{Move Stapler Pad} & 1
& 0\% & 0\%
& 5\% & 3\%
& 0\% & 1\%
& \textbf{62\%} & \textbf{57\%} \\

\textit{Pick Dual Bottles} & 2
& 25\% & 18\%
& \textbf{89\%} & 62\%
& 53\% & 51\%
& 86\% & \textbf{97\%} \\

\textit{Place A2B Right} & 1
& 19\% & 24\%
& 33\% & 34\%
& 17\% & 16\%
& \textbf{81\%} & \textbf{85\%} \\

\textit{Place Bread Basket} & 1
& 0\% & 1\%
& 4\% & 3\%
& 13\% & 9\%
& \textbf{71\%} & \textbf{62\%} \\

\textit{Place Bread Skillet} & 2
& 0\% & 0\%
& 1\% & 1\%
& 1\% & 3\%
& \textbf{63\%} & \textbf{64\%} \\

\textit{Place Cans Plasticbox} & 2
& 0\% & 0\%
& 1\% & 2\%
& 2\% & 0\%
& \textbf{61\%} & \textbf{95\%} \\

\textit{Shake Bottle Horizontally} & 1
& 96\% & 88\%
& \textbf{99\%} & \textbf{100\%}
& 97\% & 98\%
& \textbf{99\%} & 97\% \\

\midrule

\textbf{Average OOD Tasks (\%)} & --
& 27.10 & 24.40
& 34.60 & 32.30
& 30.30 & 29.20
& \textbf{77.10} & \textbf{76.90} \\

\bottomrule
\end{tabular}
\endgroup

\vspace{10pt}

\caption{
\textbf{Per-task results of general VLA baselines on the 40 ID tasks of RoboTwin 2.0.}
We report success rates (\%) for the 40 ID tasks under the Easy and Hard settings.
}
\label{tab:id_baseline_per_task_results}

\begingroup
\relscale{0.86}
\setlength{\tabcolsep}{4.5pt}
\renewcommand{\arraystretch}{0.95}

\begin{tabular}{@{}lccccccc@{}}
\toprule
\multirow{2}{*}{\textbf{Simulation Task}}
& \multirow{2}{*}{\textbf{Horizon}}
& \multicolumn{2}{c}{$\pi_0$}
& \multicolumn{2}{c}{$\pi_{0.5}$}
& \multicolumn{2}{c}{X-VLA} \\
\cmidrule(lr){3-4}
\cmidrule(lr){5-6}
\cmidrule(lr){7-8}

& & Easy & Hard
& Easy & Hard
& Easy & Hard \\
\midrule

\textit{Beat Block Hammer} & 1
& 96\% & 87\%
& 94\% & 93\%
& 95\% & 86\% \\

\textit{Blocks Ranking RGB} & 3
& 20\% & 55\%
& 96\% & 92\%
& 95\% & 92\% \\

\textit{Click Alarmclock} & 1
& 98\% & 96\%
& 99\% & 98\%
& 3\% & 7\% \\

\textit{Dump Bin Bigbin} & 1
& 78\% & 66\%
& 85\% & 84\%
& 54\% & 58\% \\

\textit{Grab Roller} & 1
& 96\% & 96\%
& 100\% & 99\%
& 96\% & 94\% \\

\textit{Handover Block} & 2
& 19\% & 8\%
& 78\% & 35\%
& 72\% & 62\% \\

\textit{Handover Mic} & 2
& 94\% & 99\%
& 94\% & 96\%
& 99\% & 99\% \\

\textit{Hanging Mug} & 2
& 14\% & 13\%
& 39\% & 28\%
& 48\% & 46\% \\

\textit{Lift Pot} & 1
& 55\% & 62\%
& 88\% & 83\%
& 96\% & 94\% \\

\textit{Move Can Pot} & 1
& 85\% & 72\%
& 81\% & 83\%
& 92\% & 83\% \\

\textit{Move Pillbottle Pad} & 1
& 54\% & 40\%
& 87\% & 76\%
& 92\% & 79\% \\

\textit{Move Playingcard Away} & 1
& 71\% & 56\%
& 93\% & 86\%
& 82\% & 83\% \\

\textit{Open Laptop} & 1
& 86\% & 87\%
& 93\% & 96\%
& 90\% & 93\% \\

\textit{Open Microwave} & 1
& 59\% & 67\%
& 53\% & 63\%
& 37\% & 49\% \\

\textit{Pick Diverse Bottles} & 2
& 27\% & 18\%
& 81\% & 64\%
& 57\% & 47\% \\

\textit{Place A2B Left} & 1
& 50\% & 36\%
& 91\% & 85\%
& 42\% & 45\% \\

\textit{Place Burger Fries} & 2
& 38\% & 32\%
& 88\% & 79\%
& 97\% & 72\% \\

\textit{Place Can Basket} & 2
& 56\% & 58\%
& 77\% & 67\%
& 84\% & 61\% \\

\textit{Place Container Plate} & 1
& 96\% & 92\%
& 94\% & 93\%
& 94\% & 99\% \\

\textit{Place Dual Shoes} & 2
& 71\% & 76\%
& 71\% & 62\%
& 81\% & 81\% \\

\textit{Place Empty Cup} & 1
& 96\% & 87\%
& 100\% & 96\%
& 90\% & 88\% \\

\textit{Place Fan} & 1
& 67\% & 68\%
& 80\% & 85\%
& 72\% & 73\% \\

\textit{Place Mouse Pad} & 1
& 23\% & 16\%
& 41\% & 41\%
& 53\% & 52\% \\

\textit{Place Object Basket} & 2
& 83\% & 79\%
& 77\% & 79\%
& 77\% & 71\% \\

\textit{Place Object Scale} & 1
& 56\% & 49\%
& 88\% & 81\%
& 79\% & 69\% \\

\textit{Place Object Stand} & 1
& 90\% & 83\%
& 100\% & 98\%
& 91\% & 84\% \\

\textit{Place Phone Stand} & 1
& 52\% & 35\%
& 78\% & 75\%
& 88\% & 82\% \\

\textit{Place Shoe} & 1
& 88\% & 79\%
& 100\% & 99\%
& 96\% & 92\% \\

\textit{Press Stapler} & 1
& 56\% & 47\%
& 80\% & 81\%
& 62\% & 54\% \\

\textit{Put Bottles Dustbin} & 3
& 54\% & 66\%
& 74\% & 80\%
& 74\% & 77\% \\

\textit{Put Object Cabinet} & 2
& 42\% & 32\%
& 76\% & 64\%
& 63\% & 48\% \\

\textit{Rotate QRcode} & 1
& 92\% & 85\%
& 100\% & 100\%
& 84\% & 87\% \\

\textit{Scan Object} & 2
& 37\% & 41\%
& 63\% & 64\%
& 55\% & 47\% \\

\textit{Shake Bottle} & 1
& 100\% & 99\%
& 100\% & 99\%
& 99\% & 97\% \\

\textit{Stack Blocks Three} & 3
& 65\% & 49\%
& 84\% & 72\%
& 68\% & 53\% \\

\textit{Stack Blocks Two} & 2
& 74\% & 64\%
& 100\% & 93\%
& 94\% & 90\% \\

\textit{Stack Bowls Three} & 3
& 60\% & 58\%
& 79\% & 72\%
& 73\% & 72\% \\

\textit{Stack Bowls Two} & 2
& 85\% & 85\%
& 93\% & 95\%
& 92\% & 91\% \\

\textit{Stamp Seal} & 1
& 68\% & 57\%
& 78\% & 72\%
& 61\% & 50\% \\

\textit{Turn Switch} & 1
& 60\% & 64\%
& 83\% & 87\%
& 55\% & 54\% \\

\midrule

\textbf{Average ID Tasks (\%)} & --
& 65.28 & 61.48
& 83.90 & 79.88
& 75.80 & 71.53 \\

\bottomrule
\end{tabular}

\endgroup
\end{table*}

\clearpage

\begin{table*}[t]
\centering
\caption{
\textbf{Per-task ablation of keypose guidance and conditioning on RoboTwin 2.0.}
We report success rates (\%) on the 10 OOD tasks under the Easy and Hard settings.
}
\label{tab:ablation_per_task_results}

\begingroup
\scriptsize
\setlength{\tabcolsep}{2.2pt}
\renewcommand{\arraystretch}{1.05}

\begin{tabular}{@{}
p{2.80cm}
C{0.80cm}
C{0.65cm}C{0.65cm}|
*{10}{C{0.65cm}}
@{}}
\toprule

\multirow{2}{*}{\textbf{Simulation Task}}
& \multirow{2}{*}{\textbf{Horizon}}
& \multicolumn{2}{c|}{Oracle}
& \multicolumn{2}{c}{\textbf{Ours}}
& \multicolumn{2}{c}{\makecell{Dual\\Stream}}
& \multicolumn{2}{c}{\makecell{Action\\Expert}}
& \multicolumn{2}{c}{\makecell{w/o\\Keypose}}
& \multicolumn{2}{c}{\makecell{w/o\\Dropout}} \\
\cmidrule(lr){3-4}
\cmidrule(lr){5-6}
\cmidrule(lr){7-8}
\cmidrule(lr){9-10}
\cmidrule(lr){11-12}
\cmidrule(lr){13-14}

&
& Easy & Hard
& Easy & Hard
& Easy & Hard
& Easy & Hard
& Easy & Hard
& Easy & Hard \\
\midrule

\textit{Adjust Bottle} & 1
& 94\% & 86\%
& 98\% & \textbf{74\%}
& \textbf{99\%} & 72\%
& 91\% & 68\%
& 14\% & 13\%
& 91\% & 71\% \\

\textit{Blocks Ranking Size} & 3
& 63\% & 59\%
& \textbf{50\%} & \textbf{46\%}
& 44\% & 45\%
& 31\% & 38\%
& 11\% & 9\%
& 29\% & 24\% \\

\textit{Click Bell} & 1
& 100\% & 100\%
& \textbf{100\%} & 92\%
& \textbf{100\%} & 90\%
& \textbf{100\%} & 89\%
& 89\% & \textbf{96\%}
& \textbf{100\%} & 82\% \\

\textit{Move Stapler Pad} & 1
& 98\% & 93\%
& \textbf{62\%} & \textbf{57\%}
& 53\% & 38\%
& 37\% & 45\%
& 5\% & 3\%
& 54\% & 45\% \\

\textit{Pick Dual Bottles} & 2
& 89\% & 89\%
& 86\% & 97\%
& 85\% & 99\%
& 68\% & \textbf{100\%}
& 89\% & 62\%
& \textbf{90\%} & 91\% \\

\textit{Place A2B Right} & 1
& 94\% & 92\%
& 81\% & 85\%
& 82\% & \textbf{86\%}
& 80\% & 67\%
& 33\% & 34\%
& \textbf{84\%} & 77\% \\

\textit{Place Bread Basket} & 1
& 89\% & 97\%
& \textbf{71\%} & 62\%
& 66\% & \textbf{64\%}
& 52\% & 57\%
& 4\% & 3\%
& 67\% & 58\% \\

\textit{Place Bread Skillet} & 2
& 88\% & 86\%
& \textbf{63\%} & 64\%
& 62\% & 67\%
& 35\% & 37\%
& 1\% & 1\%
& 56\% & \textbf{71\%} \\

\textit{Place Cans Plasticbox} & 2
& 44\% & 41\%
& 61\% & \textbf{95\%}
& 57\% & \textbf{95\%}
& 17\% & 14\%
& 1\% & 2\%
& \textbf{64\%} & \textbf{95\%} \\

\textit{Shake Bottle Horizontally} & 1
& 98\% & 98\%
& \textbf{99\%} & 97\%
& 90\% & 98\%
& 86\% & 99\%
& \textbf{99\%} & \textbf{100\%}
& 92\% & 97\% \\

\midrule

\textbf{Average OOD Tasks} & --
& 85.70 & 84.10
& \textbf{77.10} & \textbf{76.90}
& 73.80 & 75.40
& 59.70 & 61.40
& 34.60 & 32.30
& 72.70 & 71.10 \\

\bottomrule
\end{tabular}

\endgroup
\end{table*}

\begin{table*}[t]
\centering

\caption{
\textbf{Per-task ablation of equivariant keypose prediction, scheduling, and control on RoboTwin 2.0.}
We report success rates (\%) on the 10 OOD tasks of RoboTwin 2.0 under the Easy and Hard settings.
}
\label{tab:scheduling_control_per_task_results}

\begingroup
\scriptsize
\setlength{\tabcolsep}{3.8pt}
\renewcommand{\arraystretch}{0.98}

\begin{tabular}{@{}
p{3.2cm}
C{0.8cm}
*{8}{C{0.8cm}}
@{}}
\toprule

\multirow{2}{*}{\textbf{Simulation Task}}
& \multirow{2}{*}{\textbf{Horizon}}
& \multicolumn{2}{c}{\textbf{Ours}}
& \multicolumn{2}{c}{\makecell{Non-\\Equivariant}}
& \multicolumn{2}{c}{\makecell{Reach\\Scheduler}}
& \multicolumn{2}{c}{\makecell{Interpolation\\Planning}} \\
\cmidrule(lr){3-4}
\cmidrule(lr){5-6}
\cmidrule(lr){7-8}
\cmidrule(lr){9-10}

&
& Easy & Hard
& Easy & Hard
& Easy & Hard
& Easy & Hard \\
\midrule

\textit{Adjust Bottle} & 1
& \textbf{98\%} & 74\%
& 41\% & 29\%
& 96\% & \textbf{77\%}
& 93\% & 72\% \\

\textit{Blocks Ranking Size} & 3
& \textbf{50\%} & \textbf{46\%}
& 17\% & 15\%
& 35\% & 30\%
& 3\% & 2\% \\

\textit{Click Bell} & 1
& \textbf{100\%} & \textbf{92\%}
& 91\% & 87\%
& \textbf{100\%} & \textbf{92\%}
& 86\% & 62\% \\

\textit{Move Stapler Pad} & 1
& \textbf{62\%} & \textbf{57\%}
& 21\% & 14\%
& 54\% & 52\%
& 19\% & 0\% \\

\textit{Pick Dual Bottles} & 2
& 86\% & \textbf{97\%}
& 73\% & 80\%
& 62\% & 63\%
& \textbf{87\%} & 91\% \\

\textit{Place A2B Right} & 1
& \textbf{81\%} & \textbf{85\%}
& 41\% & 37\%
& 73\% & 74\%
& 45\% & 83\% \\

\textit{Place Bread Basket} & 1
& \textbf{71\%} & \textbf{62\%}
& 11\% & 13\%
& 11\% & 25\%
& 0\% & 0\% \\

\textit{Place Bread Skillet} & 2
& 63\% & \textbf{64\%}
& 15\% & 25\%
& 42\% & 48\%
& \textbf{68\%} & 48\% \\

\textit{Place Cans Plasticbox} & 2
& 61\% & \textbf{95\%}
& 23\% & 18\%
& 53\% & 41\%
& \textbf{62\%} & 77\% \\

\textit{Shake Bottle Horizontally} & 1
& \textbf{99\%} & 97\%
& 88\% & 90\%
& 87\% & 88\%
& 93\% & \textbf{100\%} \\

\midrule

\textbf{Average OOD Tasks} & --
& \textbf{77.10} & \textbf{76.90}
& 42.10 & 40.80
& 61.30 & 59.00
& 55.60 & 53.50 \\

\bottomrule
\end{tabular}

\endgroup
\end{table*}

\subsection{Ablation Details}
\label{app:ablation_details}

\paragraph{Reach Scheduler.}
For this ablation, we retain the same predicted keyposes and VLA policy but
replace the proposed time-based scheduler with a geometric switching criterion.
The current keypose is advanced once the end-effector of every active arm is
within 2\,cm of its corresponding target position; orientation is not used for
switching.

\begin{wrapfigure}[13]{r}{0.48\textwidth}
    \vspace{-2.5em}
    \centering
    \includegraphics[width=\linewidth]{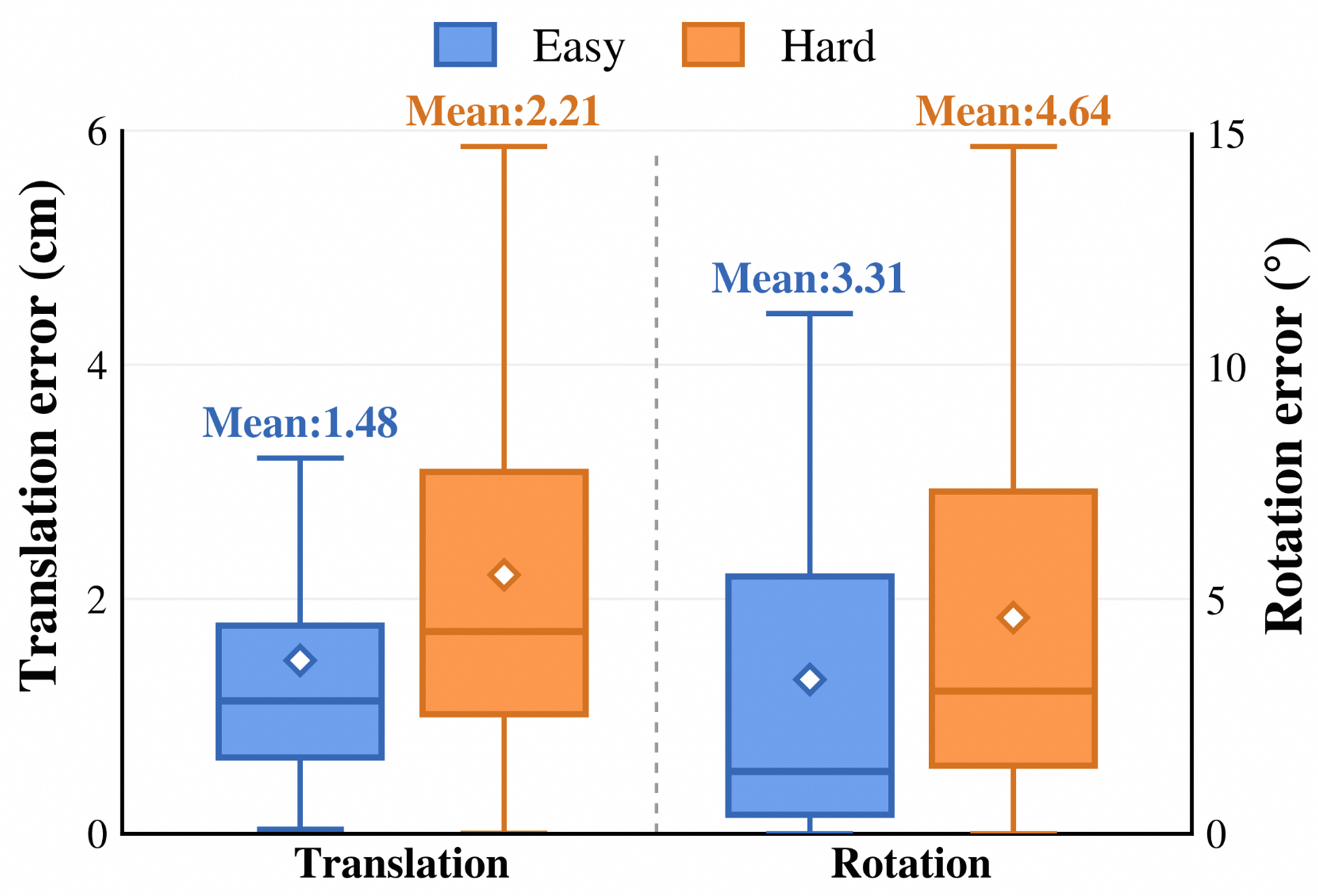}
    \caption{
    \textbf{Keypose prediction errors on the 10 OOD tasks of RoboTwin 2.0.}
    }
    \label{fig:keypose_error}
    \vspace{3em}
\end{wrapfigure}

\paragraph{Interpolation Planning.}
For this ablation, we remove the VLA policy and directly
execute the predicted keypose sequence using deterministic $\mathrm{SE}(3)$
interpolation. For each segment, the number of interpolation steps is
$n=\min\{120,\max(\lceil d_p/1\,\mathrm{cm}\rceil,
\lceil d_R/15^\circ\rceil,1)\}$,
where $d_p$ and $d_R$ denote the translational and rotational distances,
respectively. Dual-arm segments use the larger step count required by either
arm for synchronized execution. Positions are linearly interpolated, while orientations use shortest-path quaternion SLERP.

\paragraph{Keypose Prediction Accuracy.}
We additionally evaluate the geometric accuracy of the keyposes predicted by
\equikey on the 10 OOD tasks of RoboTwin 2.0, \rev{each with
5 different spatial object configurations.}
As shown in Fig.~\ref{fig:keypose_error}, the mean translation errors are
1.48/2.21\,cm under the Easy/Hard settings, respectively, while
the corresponding mean rotation errors are $3.31^\circ$/$4.64^\circ$.
These results show that the predicted keyposes remain geometrically accurate
under both evaluation settings.

\paragraph{Non-Equivariant Keypose Predictor.}
\rev{
To isolate the contribution of SE(3)-equivariance,
we construct a non-equivariant baseline by replacing
all equivariant modules in \equikey with standard
Point Transformer blocks~\citep{9710703}.
The baseline preserves the same object-centric hierarchical
prediction pipeline, including keypose assignments,
point-cloud cropping, and pose decoding, while removing
explicit equivariance constraints from feature learning.
Both variants are trained using identical one-shot demonstrations,
keypose supervision, data augmentation, and training protocols.
During evaluation, the predicted keyposes are fed into
the same frozen \equikeyvla and temporal scheduler, ensuring a consistent evaluation protocol. We find that its mean keypose translation errors are
8.7/11.6\,cm under the Easy/Hard settings, respectively,
while the corresponding mean rotation errors are
$28.3^\circ$/$34.1^\circ$.
This is mainly because \equikey benefits from architectural
SE(3)-equivariance, enabling spatial generalization from
a single demonstration, whereas the non-equivariant predictor
relies on data augmentation and struggles to generalize
in the one-shot setting.
Consequently, its less accurate keypose predictions
provide less reliable geometric guidance, reducing
task success rates from 77.1\%/76.9\% to
42.1\%/40.8\% on OOD Easy/Hard.
}

\section{Real-World Setup and Task Details}
\label{app:real_world_setup}

\begin{center}
    \includegraphics[width=\linewidth]{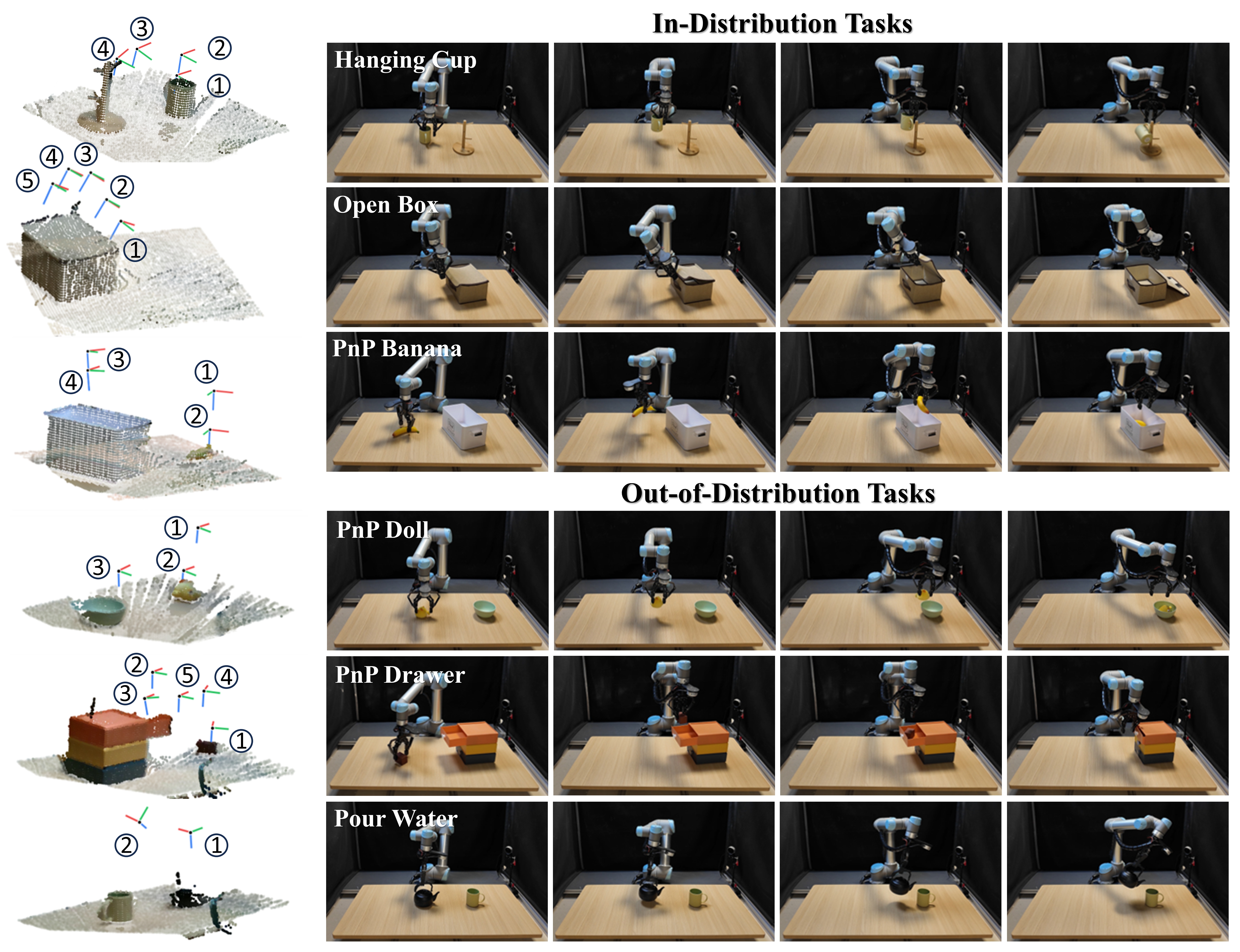}
    \captionof{figure}{
    \textbf{Real-world tasks.} The top three rows correspond to the ID tasks, while the bottom three rows show the OOD tasks. The left column visualizes the predicted \equikey keypose sequence for each task, and the remaining columns show the task execution process.
    }
    \label{fig:real_exp_seq}
\end{center}


\paragraph{Hardware and Control Setup.}
Our real-world platform consists of a 6-DoF UR5 arm equipped with a
parallel-jaw gripper and two RealSense L515 cameras, including a global
camera and a wrist-mounted camera. For data collection, we use a
3Dconnexion SpaceMouse for teleoperation. The SpaceMouse commands are sent
to the robot through Cartesian velocity control at 15\,Hz, with a 7-dimensional
action space defined as
$a_t=[\Delta x,\Delta y,\Delta z,\Delta\theta_x,\Delta\theta_y,
\Delta\theta_z,g_t]\in\mathbb{R}^6\times[0,1]$.
During policy inference, the UR5 is controlled through the RTDE interface
using Cartesian end-effector position control at 15\,Hz. We set the action
chunk size to 30 and employ RTC~\citep{black2026real} for smoother execution.
The complete model inference and robot control pipeline runs on a local PC
equipped with an Intel Core i7-12700KF 3.6\,GHz CPU, 32\,GB RAM, and an
NVIDIA RTX 4070 GPU. Hand--eye calibration between the camera and robot is performed using a
checkerboard. The resulting extrinsic transformation is then used to transform
the point cloud from the global camera frame into the robot base frame.

\paragraph{Task Details.}
Demonstrations are collected via teleoperation at 15\,Hz. We collect 50
demonstrations for each of the 3 ID tasks (150 in
total), and only one demonstration for each of the 3 OOD tasks
(3 in total), as shown in Fig.~\ref{fig:real_exp_seq}. All demonstrations are collected within the
Area-ID region illustrated in Fig.~\ref{fig:real_exp}. The task instructions and average
trajectory lengths are detailed below.
\begin{itemize}[leftmargin=2em, nosep]
    \item \textit{Hanging Cup:} ``Pick up the cup and hang it on the angled rack.'' (632 steps)
    \item \textit{Open Box:} ``Open the lid of the canvas box.'' (297 steps)
    \item \textit{PnP Banana:} ``Pick up the banana and put it in the white box.'' (610 steps)
    \item \textit{PnP Doll:} ``Move the yellow doll into the green bowl.'' (583 steps)
    \item \textit{PnP Drawer:} ``Place the block inside the drawer and then push the drawer closed.'' (702 steps)
    \item \textit{Pour Water:} ``Grasp the black teapot, tilt it, and pour water into the cup.'' (571 steps)
\end{itemize}

\begin{table*}[t]
\centering
\caption{
\textbf{Per-task real-world evaluation results.}
Success rates are reported for each real-world task. For ID tasks, we report
the pooled results over 20 rollouts, together with separate results for the
Area-ID and Area-OOD settings, with 10 rollouts in each setting. For OOD
tasks, results are pooled over 20 rollouts per task.
}
\label{tab:per_task_real_world_results}

\small
\setlength{\tabcolsep}{6pt}
\renewcommand{\arraystretch}{1.15}

\begin{tabular}{lccccccc}
\toprule
\textbf{Task Name}
& $\pi_0$
& \pio
& X-VLA
& FLA
& FTM
& LoRA
& \textbf{Ours} \\
\midrule

\multicolumn{8}{l}{
\textit{\textbf{In-Distribution (ID) Tasks}}
} \\

\textit{Hanging Cup}
& 45.0 & 50.0 & 35.0
& 45.0 & 40.0 & 55.0 & 65.0 \\

\quad {\footnotesize + Area-ID}
& 90.0 & 100.0 & 70.0
& 90.0 & 80.0 & 100.0 & 80.0 \\

\quad {\footnotesize + Area-OOD}
& 0.0 & 0.0 & 0.0
& 0.0 & 0.0 & 10.0 & 50.0 \\

\textit{Open Box}
& 60.0 & 60.0 & 40.0
& 60.0 & 60.0 & 60.0 & 95.0 \\

\quad {\footnotesize + Area-ID}
& 100.0 & 90.0 & 80.0
& 90.0 & 90.0 & 90.0 & 100.0 \\

\quad {\footnotesize + Area-OOD}
& 20.0 & 30.0 & 0.0
& 30.0 & 30.0 & 30.0 & 90.0 \\

\textit{PnP Banana}
& 40.0 & 45.0 & 35.0
& 45.0 & 50.0 & 45.0 & 75.0 \\

\quad {\footnotesize + Area-ID}
& 80.0 & 90.0 & 70.0
& 90.0 & 90.0 & 90.0 & 90.0 \\

\quad {\footnotesize + Area-OOD}
& 0.0 & 0.0 & 0.0
& 0.0 & 10.0 & 0.0 & 60.0 \\

\midrule

\rowcolor{blue!10}
\textbf{Average ID}
& 48.3 & 51.7 & 36.7
& 50.0 & 50.0 & 53.3 & \textbf{78.3} \\

\rowcolor{gray!5}
\quad {\footnotesize + Area-ID}
& 90.0 & 93.3 & 73.3
& 90.0 & 86.7 & 93.3 & 90.0 \\

\rowcolor{gray!5}
\quad {\footnotesize + Area-OOD}
& 6.7 & 10.0 & 0.0
& 10.0 & 13.3 & 13.3 & \textbf{66.7} \\

\midrule

\multicolumn{8}{l}{
\textit{\textbf{Out-of-Distribution (OOD) Tasks}}
} \\

\textit{PnP Doll}
& 20.0 & 25.0 & 10.0
& 25.0 & 30.0 & 30.0 & 70.0 \\

\textit{PnP Drawer}
& 10.0 & 10.0 & 0.0
& 15.0 & 15.0 & 15.0 & 75.0 \\

\textit{Pour Water}
& 0.0 & 0.0 & 0.0
& 5.0 & 0.0 & 10.0 & 75.0 \\

\midrule

\rowcolor{blue!10}
\textbf{Average OOD}
& 10.0 & 11.7 & 3.3
& 15.0 & 15.0 & 18.3 & \textbf{73.3} \\

\bottomrule
\end{tabular}
\end{table*}

\section{Robustness of One-Shot Adaptation}
\label{app:oneshot_robustness}

\paragraph{VLM Annotation Accuracy}

\rev{To evaluate the reliability of automatic keypose annotation,
we sample 30 demonstration videos across the 10 OOD tasks
and compare the generated annotations against
independently annotated human references.
We evaluate three metrics:
(1) \textbf{Milestone F1}, using one-to-one temporal matching
with a tolerance of 3\% of the video duration;
(2) \textbf{Acting-arm Accuracy}, measuring the correctness
of left/right/dual arm assignments; and
(3) \textbf{Object Assignment Accuracy}, measuring the
correctness of stage-relevant object identification.
The VLM achieves 92.6\% Milestone F1, 95.7\% acting-arm accuracy,
and 92.8\% object assignment accuracy, demonstrating
the reliability of the automatically generated annotations.}

\begin{table*}[t]
\centering

\caption{
\textbf{Per-task robustness to temporal scheduling perturbations on RoboTwin 2.0.}
We report success rates (\%) across 10 OOD tasks under the Easy and Hard settings,
with normalized keypose timestamps perturbed by different magnitudes $\delta$.
}
\label{tab:temporal_perturbation_results}

\begingroup
\scriptsize
\setlength{\tabcolsep}{3.5pt}
\renewcommand{\arraystretch}{0.98}

\begin{tabular}{@{}
p{3.2cm}
C{0.75cm}
*{8}{C{0.77cm}}
@{}}
\toprule

\multirow{2}{*}{\textbf{Simulation Task}}
& \multirow{2}{*}{\textbf{Horizon}}
& \multicolumn{2}{c}{\textbf{Ours}}
& \multicolumn{2}{c}{$\boldsymbol{\delta=0.01}$}
& \multicolumn{2}{c}{$\boldsymbol{\delta=0.02}$}
& \multicolumn{2}{c}{$\boldsymbol{\delta=0.03}$} \\
\cmidrule(lr){3-4}
\cmidrule(lr){5-6}
\cmidrule(lr){7-8}
\cmidrule(lr){9-10}

&
& Easy & Hard
& Easy & Hard
& Easy & Hard
& Easy & Hard \\
\midrule

\textit{Adjust Bottle} & 1
& \textbf{98\%} & \textbf{74\%}
& \textbf{98\%} & \textbf{74\%}
& 97\% & \textbf{74\%}
& 96\% & 73\% \\

\textit{Blocks Ranking Size} & 3
& \textbf{50\%} & \textbf{46\%}
& 46\% & 45\%
& 44\% & 42\%
& 36\% & 32\% \\

\textit{Click Bell} & 1
& \textbf{100\%} & \textbf{92\%}
& \textbf{100\%} & 91\%
& 99\% & 90\%
& 99\% & 91\% \\

\textit{Move Stapler Pad} & 1
& \textbf{62\%} & \textbf{57\%}
& 60\% & 54\%
& 58\% & 53\%
& 55\% & 51\% \\

\textit{Pick Dual Bottles} & 2
& \textbf{86\%} & \textbf{97\%}
& 85\% & 95\%
& 83\% & 91\%
& 80\% & 87\% \\

\textit{Place A2B Right} & 1
& \textbf{81\%} & \textbf{85\%}
& 80\% & 84\%
& 79\% & 83\%
& 75\% & 78\% \\

\textit{Place Bread Basket} & 1
& \textbf{71\%} & \textbf{62\%}
& \textbf{71\%} & \textbf{62\%}
& 70\% & \textbf{62\%}
& 66\% & 60\% \\

\textit{Place Bread Skillet} & 2
& \textbf{63\%} & \textbf{64\%}
& 58\% & 61\%
& 55\% & 55\%
& 49\% & 51\% \\

\textit{Place Cans Plasticbox} & 2
& \textbf{61\%} & \textbf{95\%}
& 59\% & 91\%
& 57\% & 90\%
& 53\% & 84\% \\

\textit{Shake Bottle Horizontally} & 1
& \textbf{99\%} & \textbf{97\%}
& 98\% & 96\%
& \textbf{99\%} & 96\%
& 98\% & 96\% \\

\midrule

\textbf{Average OOD Tasks} & --
& \textbf{77.10} & \textbf{76.90}
& 75.50 & 75.30
& 74.10 & 73.60
& 70.70 & 70.30 \\

\bottomrule
\end{tabular}

\endgroup
\end{table*}

\begin{wraptable}{r}{0.52\textwidth}
\vspace{-1.5em}
\centering
\caption{
\textbf{Demonstration Sensitivity.}
Mean $\pm$ standard deviation of success rates (\%).
}
\label{tab:demo_sensitivity}

\small
\setlength{\tabcolsep}{4pt}
\renewcommand{\arraystretch}{1.15}

\begin{tabular}{lcc}
\toprule
\textbf{Task}
& \textbf{Mean (\%)}
& \textbf{Std (\%)} \\
\midrule

\textit{Blocks Ranking Size}
& 49.33 & 2.08 \\

\textit{Place Bread Basket}
& 71.33 & 0.58 \\

\textit{Place Cans Plasticbox}
& 60.00 & 1.00 \\

\bottomrule
\end{tabular}
\vspace{-0.8em}
\end{wraptable}

\paragraph{Sensitivity to Demonstration Selection.}
\rev{To evaluate sensitivity to the choice of one-shot demonstration,
we randomly select 3 tasks from the 10 OOD tasks:
\textit{Blocks Ranking Size}, \textit{Place Bread Basket},
and \textit{Place Cans Plasticbox}.
For each task, we randomly sample 3 different demonstrations
and independently train an \equikey predictor using each demonstration,
while keeping the pretrained \equikeyvla frozen.
Each trained model is evaluated over 100 rollouts.
As shown in Table~\ref{tab:demo_sensitivity},
we report the mean and standard deviation of success rates
across the 3 demonstrations to assess the robustness
of our method to demonstration selection.
}

\paragraph{Robustness to Temporal Scheduling Perturbations.}
\rev{
To evaluate the robustness of our time-based keypose scheduler,
we perturb each normalized keypose timestamp $r_i$ as
$\tilde{r}_i = r_i + \epsilon_i$,
where $\epsilon_i \sim \mathcal{U}(-\delta/2, \delta/2)$
and $\delta \in \{0.01, 0.02, 0.03\}$.
The perturbed timestamps are constrained to $[0,1]$
while preserving their temporal order.
As shown in Table~\ref{tab:temporal_perturbation_results},
our method maintains success rates of 70.7\%/70.3\%
under the largest perturbation, compared with
77.1\%/76.9\% without perturbation.
Short-horizon tasks ($H=1$) generally exhibit smaller
performance drops, whereas long-horizon tasks ($H\geq 2$)
are more sensitive to temporal misalignment.
These results demonstrate that our scheduling strategy
remains robust under moderate temporal perturbations.
}

\section{Visualization of Object-Bound Stage Assignments}
\label{app:object_stage}

\begin{figure}[H]
    \centering
    \includegraphics[width=\textwidth]{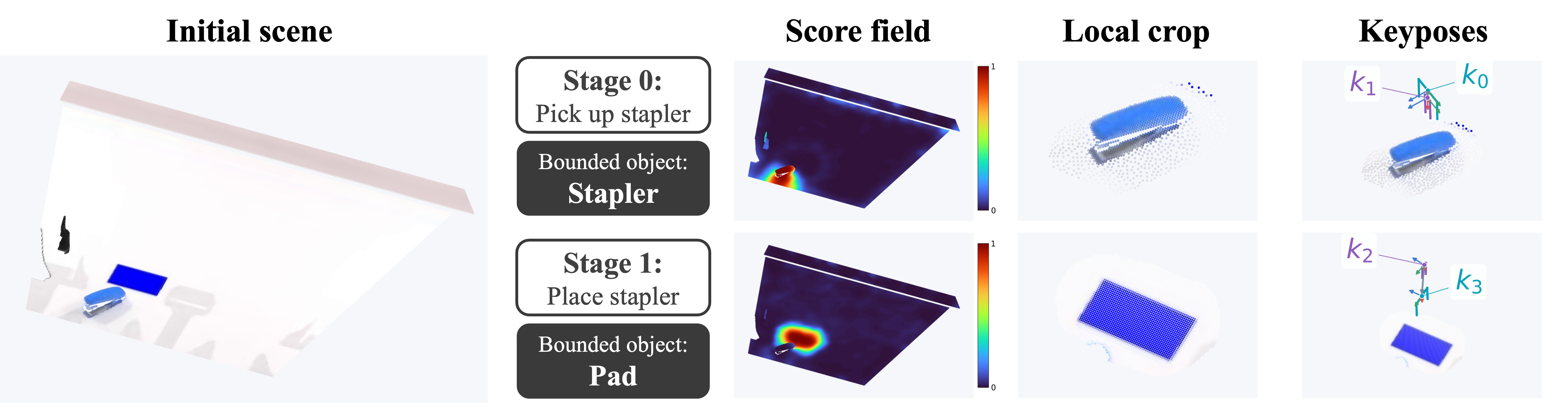}
    \caption{
    \textbf{Visualization of object-bound keypose prediction
    in Move Stapler Pad.} Grasp keyposes ($k_0,k_1$) are anchored to the stapler,
    while placement keyposes ($k_2,k_3$) are anchored to
    the pad.
    }
    \label{fig:object_bound_stages}
\end{figure}

\FloatBarrier

\end{document}